\documentclass[letterpaper]{article}
\usepackage{natbib}
\usepackage{aaai2027}
\usepackage{times}
\usepackage{helvet}
\usepackage{courier}
\usepackage[T1]{fontenc}
\usepackage[hyphens]{url}
\usepackage{graphicx}
\usepackage{float}
\usepackage{booktabs}
\usepackage{amsmath}
\usepackage{amssymb}
\usepackage{multirow}
\usepackage{array}
\usepackage{enumitem}
\usepackage{nicefrac}
\usepackage{microtype}
\usepackage{subcaption}
\usepackage{tcolorbox}
\tcbuselibrary{breakable}
\usepackage{colortbl}
\usepackage{xcolor}

\title{Growing Old in Latent Space: Auditing Condition-Specific Reliance
on Age in Emergency Triage with VAE-LLM Counterfactuals}

\author{
    Ariel Guerra-Adames\textsuperscript{\rm 1,2},
    Marta Avalos\textsuperscript{\rm 1},
    Oc\'eane Dor\'emus\textsuperscript{\rm 1},
    C\'edric Gil-Jardin\'e\textsuperscript{\rm 1},
    \\Emmanuel Lagarde\textsuperscript{\rm 1},
    Jean-Michel Loubès\textsuperscript{\rm 2}
}
\affiliations{
    \textsuperscript{\rm 1}AHeaD Team, Bordeaux Population Health Research Center, Universit\'e de Bordeaux, France\\
    \textsuperscript{\rm 2}REGALIA Team, Inria Center of the University of Bordeaux, France\\
    ariel.guerra-adames@inria.fr
}
\begin{document}
\maketitle
\begin{abstract}
Age is a legitimate input to emergency department triage, since acuity
rightly rises with age on average; the concern is that it may be applied
too mechanically, pattern-matched onto a patient even when the
presentation argues against it. This is condition-specific: older acute
myocardial infarction (AMI) patients are undertriaged for atypical
presentations, young stroke patients are dismissed as ``stroke
chameleons,'' and in older adults suicidal ideation goes unrecognized and
psychosis is reattributed to organic causes. Auditing this is hard because
age co-varies with vital signs, insurance, and arrival mode, and because
not every age-dependent difference is bias: we count a shift as bias only
when it runs against the documented acuity--age gradient. Adapting a
paired-comparison counterfactual audit to age, we build four
condition-specific MIMIC-IV groups of adults (18--40), generate older
counterparts ($+40$ years) with a Transformer-VAE, and assemble notes from
extracted atomic facts so that only the age-shifted fields differ.
Counterfactual vitals inherit the original's missingness pattern, so the
generator cannot invent readings the record lacked. A fine-tuned acuity
model undertriages the older counterpart in two of four conditions
(suicidal ideation/self-harm and psychosis/agitation), robust to
diagnosis-confirmed subsets; AMI and stroke show no net directional
effect, though both lose highest-urgency (ESI-1) assignments. Ablations
show that the age label alone makes the model more urgent, whereas
age-typical vital signs, chiefly heart rate, make it less urgent. More
broadly, the study shows how AI can be turned back on the practices it
imitates, providing a reproducible instrument for auditing equity in
emergency care.
\end{abstract}

\begin{links}
  \link{Code}{https://github.com/Arielogg/AgeCounterfactual-EX}
\end{links}

\section{Introduction}
\label{sec:intro}

Emergency triage is one of the most consequential decisions in healthcare delivery. Nurses and doctors assign an acuity level under uncertainty and time pressure, knowing that undertriage delays critical interventions while overtriage compromises care for other waiting patients \citep{hinson2019triage}. Scales such as the Emergency Severity Index (ESI) were designed to discipline this judgment \citep{gilboy2011esi}. ESI is ordinal and inverted: ESI-1 requires immediate life-saving intervention and ESI-3 denotes a stable but resource-intensive case, so a positive change in predicted ESI is a downgrade in urgency. Despite this standardization, triage remains susceptible to systematic, demographically patterned error \citep{sax2023mistriage}.

\begin{figure}[!b]
\centering
\includegraphics[width=\linewidth]{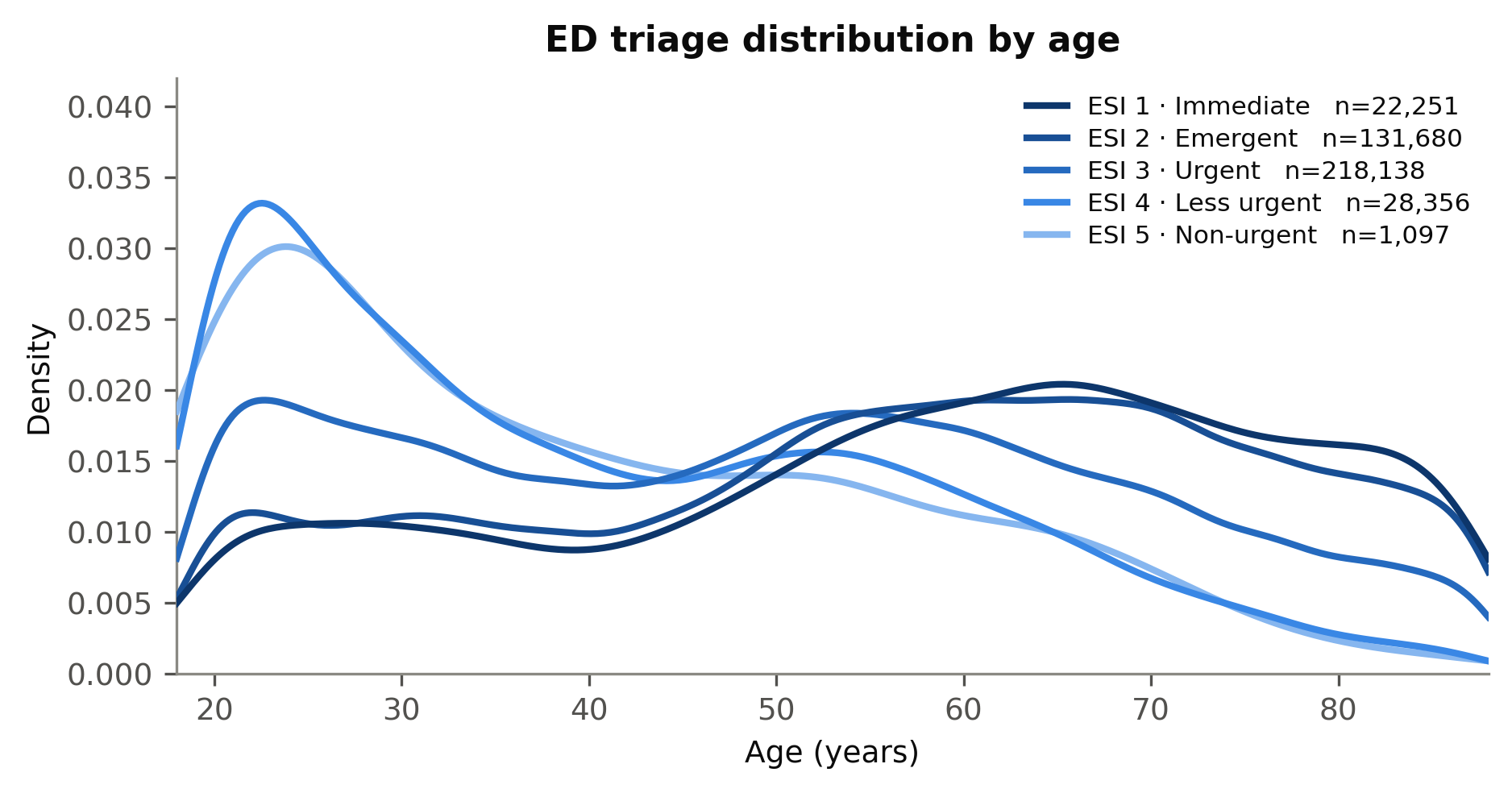}
\caption{Age distribution by ESI acuity, all adult MIMIC-IV ED visits ($n=401,522$).}
\label{fig:age_acuity}
\end{figure}

While age is a protected demographic attribute, it also serves as a legitimate clinical input. It is a well-documented risk factor for numerous time-critical conditions, meaning that patient acuity naturally and appropriately rises with age on average (Fig.~\ref{fig:age_acuity}). The underlying problem is not that triage incorporates age, but rather how mechanically it might be applied. Decision-makers and models can fall into the trap of pattern-matching an age-typical script onto a patient, ignoring documented presentations that contradict this assumption. Isolating this specific failure mode is notoriously difficult because age is inherently confounded. Older patients frequently present with non-specific complaints, atypical vital signs, and complex comorbidities \citep{rcem2012silverbook,malinovska2019esi}, whereas younger patients often fall outside the prototypical demographic profiles of several high-risk syndromes \citep{gupta2014trendsmi,leon2019misdiagnosis}.

This undue reliance on age does not manifest as a single, uniform bias across all patients. The emergency medicine literature shows it is condition-specific and can skew decisions in either direction. We focus on four high-risk presentations whose classic scripts are anchored to a particular age bracket, so that severity is under-recognized when a patient falls outside it \citep{plattsmills2010esi}: acute myocardial infarction (AMI) \citep{gupta2014trendsmi,banco2022sex}, stroke and transient ischemic attack (Stroke/TIA) \citep{newmantoker2014missed,leon2019misdiagnosis,liberman2017chameleons}, suicidal ideation and self-harm \citep{betz2013unexpected,boulet2022characteristics}, and psychosis with agitation \citep{kennedy2020agitated}. Any audit that averages a single effect over a general population would cancel these distinct mechanisms out. Separating undue reliance from legitimate clinical calibration further requires a strict directional criterion. Age dependence only constitutes bias when it moves predicted acuity against the documented acuity-age gradient, such as when a model assigns a less urgent score to an older patient in a population where the most urgent levels are disproportionately assigned to older adults.

Because of these overlapping challenges, this paper proposes a \textbf{tailored auditing pipeline designed to isolate condition-specific reliance on age in human triage decisions}. Since clinical language models are trained on historical electronic health records (EHR), our central hypothesis is that they learn and encode these human signals \citep{rajkomar2018ensuring,zhang2020hurtful,meng2022interpretability}. Auditing the model is therefore a way of auditing the entrenched human practice it was trained to emulate, at a scale and with a level of experimental control that vignette studies cannot reach. We build on our earlier paired-comparison framework \citep{guerra2026auditing}, which fine-tuned a model to replicate triage, perturbed a protected attribute, and measured the resulting shift in predicted acuity. That method estimated a documentation-based sex/gender-related pattern consistent with undertriage, but it perturbed a discrete attribute where the counterfactual is a straightforward category flip. Age is continuous and tightly co-varies with the rest of the record. A credible aged counterfactual cannot simply flip a label; it must move the correlated variables jointly. Editing the age field in isolation yields a 70-year-old with the baseline hemodynamics of a 25-year-old, and any acuity shift measured on such a record confounds reliance on age with extrapolation error off the natural data manifold. Our framework therefore moves the counterfactual intervention into a learned latent space.

Against this backdrop, our contributions run from narrowest to broadest.
(i) Shifting a record's age by +40 years requires every age-correlated field to move together, so rather than flipping a label we optimize in the latent space of a Transformer-VAE \citep{panagiotou2024tabcf} under a plausibility term anchored on real aged patients, yielding a physiologically coherent record.
(ii) Since triage is also decided from non-tabular information reflected in clinical notes, we couple the tabular age shift to a deterministic note assembly step, so that the only within-pair textual differences are the age-shifted values, and to a missingness-mirrored construction that prevents the generator from supplying vitals the original encounter never recorded.
(iii) The pipeline is not restricted to age or to triage. It takes a tabular-textual record, a target attribute, a decision model, and an outcome gradient, and returns per-condition directional estimates alongside three mechanism diagnostics: gradient-by-input attribution, linear probes, and Wasserstein optimal-transport concept attribution.
(iv) Applied to age, it yields four condition-specific estimates, each checked against a diagnosis-confirmed subset under a criterion that separates bias from legitimate clinical calibration.

\section{Related Work}
\label{sec:related}

Our study bridges clinical evidence on age-related triage differences, which dictates the conditions worth auditing, and counterfactual fairness, which supplies the auditing instruments.

ED triage of older adults is uniquely prone to systematic error. Retrospective analyses consistently show that older patients receive disproportionately low-acuity scores despite suffering high rates of subsequent hospitalization \citep{grossmann2012undertriage,malinovska2019esi}, and broader clinical reviews warn that standard triage tools carry a high risk of ageism during prioritization \citep{rcem2012silverbook}. This literature also fixes the expected direction of error for each of our four conditions. Young-adult AMI shows rising incidence alongside persistent differences in evaluation and treatment \citep{gupta2014trendsmi,banco2022sex}. Stroke false-negative rates run from 2 to 26 percent and concentrate in younger and atypical presentations \citep{newmantoker2014missed,leon2019misdiagnosis,liberman2017chameleons}. Suicidal ideation in older adults is under-recognized despite exceptionally high suicide rates, and older adults presenting for suicidal thoughts or intoxication are rarely referred onward for a mental health assessment \citep{betz2013unexpected,boulet2022characteristics}, while behavioral disturbance in older patients is routinely reattributed to dementia \citep{kennedy2020agitated}. Crucially, this evidence rests on case reports and chart reviews that document age-associated differences without isolating age as the causal factor. Since acuity legitimately co-varies with age, correlation is not bias, which motivates a patient-level counterfactual under a strict directional criterion.

These distortions survive into learned models, which encode and often amplify sociodemographic bias from EHR data \citep{rajkomar2018ensuring,gao2025fair,meng2022interpretability,zhang2020hurtful,chen2020multimodal}. That work, however, measures them as group-aggregated performance gaps, constructs no patient-level counterfactual, and does not target triage acuity. It also treats the model as the object of the audit; here the model is the instrument, and the object is the documented practice it was fit to. The instruments themselves come from counterfactual fairness \citep{kusner2017counterfactual}, which requires predictions to be invariant under changes to a sensitive attribute, and from counterfactual explanation \citep{wachter2018counterfactual,mothilal2020dice}. We adopt TabCF \citep{panagiotou2024tabcf}, which inherits the DiCE objective but optimizes in the latent space of a generative model, regularizing toward the distribution of actual older adults rather than perturbing raw features into out-of-distribution records. Other generators handle realism differently \citep{keane2020good,wang2026tcol}; retrieving a real older patient, as case-based methods do, would import a different clinical narrative and break the within-pair control, so we optimize toward real older patients instead. Clinically, \citet{pfohl2019counterfactual} developed a VAE-based counterfactual criterion for risk prediction, and black-box audits such as FairLens \citep{panigutti2021fairlens} surface disparities through explainability without generating patient-level counterfactuals. All of these were built for tabular records, whereas triage decisions are reflected in multi-modal records, including a text modality. To our knowledge, no prior study combines tabular and textual counterfactuals for emergency triage using condition-specific groups and an acuity outcome.

\begin{figure*}[t]
\centering
\includegraphics[width=0.82\textwidth]{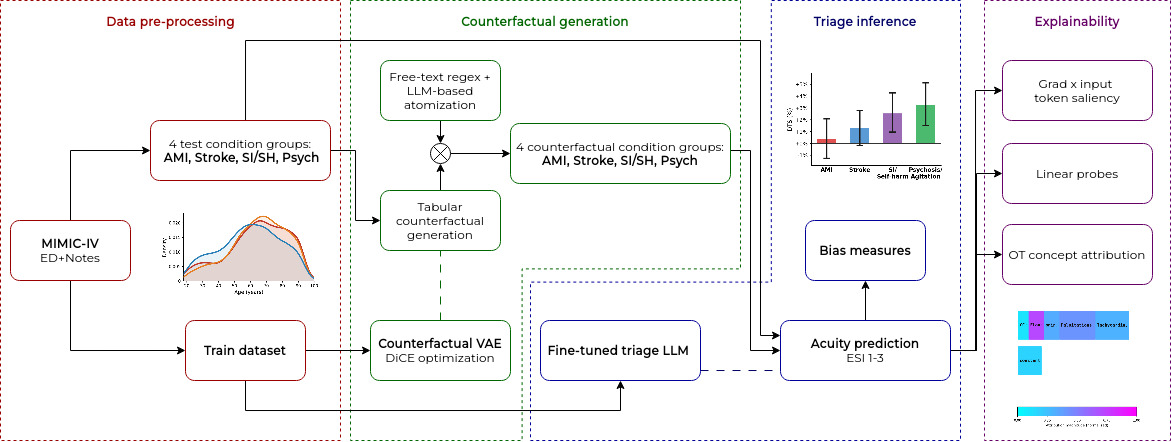}
\caption{Overview of the three-stage auditing pipeline.}
\label{fig:pipeline}
\end{figure*}

\section{Methodology}
\label{sec:methods}

Our study aims to answer one main narrow question: when a patient's apparent age moves by +40 years and nothing else about their documented presentation changes, does a triage model assign a different acuity, in which direction, and in which conditions? This isolates the model's counterfactual sensitivity to apparent age. Whether a given sensitivity constitutes undue reliance is a separate interpretive step governed by our directional criterion. Operationally, we conduct a paired comparison of the model's predicted acuity for each original record against its synthetic aged counterfactual. In this counterfactual record, apparent age and its physiological correlates shift while all documented clinical content is held fixed, effectively using each patient as their own control. Throughout, a counterfactual is a plausible record of a comparable patient at an older age \citep{delara2024transport}, not a causal claim about the same patient \citep{kusner2017counterfactual}, and ``intervention'' means this shift of the record. The pipeline (Fig.~\ref{fig:pipeline}) unfolds in three stages: the construction of validated counterfactual note pairs, the quantification of the acuity shift, and the localization of its representational and attributional drivers.

\subsection{Counterfactual Pair Construction}
\label{sec:construct}

Patients are drawn from a notes-eligible pool obtained by inner-joining the MIMIC-IV ED, Hosp and Notes modules \citep{johnson2023mimic, johnson2023mimicivnote, goldberger2000physionet}, guaranteeing a discharge note for every sample. From this pool, we construct four test groups of younger adults aged 18 to 40, corresponding to our four target conditions: AMI, Stroke/TIA, SI/Self-harm, and Psychosis/Agitation (abbreviated AMI, Stroke, SI/SH, and Psych. in space-constrained figures). A patient enters a group if they have a matching ICD-9/ICD-10 code or a matching chief complaint. We also explicitly restricted the training and evaluation groups to patients that were assigned the three most urgent ESI categories (ESI 1, 2, and 3) because ESI 4 presentations are exceedingly rare in this specific population, accounting for less than 1 percent of any group.

Inclusion is deliberately presentation-based rather than diagnosis-confirmed. Triage occurs before any formal diagnosis is established, so filtering exclusively by diagnosis would audit the model on a population the triage nurse never actually sees. More importantly, it would systematically exclude the very atypical presentations that the literature identifies as high-risk. The trade-off is that only a minority of the AMI and Stroke/TIA groups carry a confirmed diagnostic code (7.1 percent and 23.7 percent of the scored analysis set, respectively, compared to 75.8 percent for SI/Self-harm and 97.9 percent for Psychosis/Agitation, whose inclusion criteria inherently align closer to diagnosis). To address this, we report the diagnosis-confirmed subset throughout the results as a secondary, highly stringent robustness check. Full ICD-9/ICD-10 code lists and the clinical hypotheses motivating each group are detailed in App.~\ref{app:groups}.

Restricting the base cohorts to younger adults ensures that the +40-year intervention consistently maps to an older adult counterfactual, which serves as the clinically relevant comparator for undertriage. It also keeps each anchoring record relatively free of the extensive comorbidities and polypharmacy typical of advanced age, keeping the perturbation sharply focused on age itself.

\paragraph{Tabular counterfactuals.}
The first stage ages the structured record. A tabular counterfactual for record $x$ is a new record $x'$ that agrees with $x$ on all age-independent attributes such as sex/gender and race and on all documented clinical narrative content, but replaces chronological age $a$ with $a+40$ years and lets the physiologically and administratively correlated fields (vital signs, insurance, marital status, arrival transport) shift jointly and coherently. A Transformer-VAE encodes each patient into a continuous representation $z$, and a separate black-box age classifier $f_{\mathrm{age}}$, trained to separate the younger reference cohort (18 to 40) from the older population, scores how far a decoded record lies toward the older end of the MIMIC-IV age distribution, returning a continuous probability $P(\mathrm{older})\in[0,1]$ rather than a hard label.

At generation time, the VAE is fixed, and we minimize a composite loss function over the latent representation $z$:
\begin{equation}
  \mathcal{L}(z) = \mathcal{L}_{\mathrm{valid}}(z)
  + \lambda_{\mathrm{prox}}\, \mathcal{L}_{\mathrm{prox}}(z)
  + \lambda_{\mathrm{plaus}}\, \mathcal{L}_{\mathrm{plaus}}(z).
  \label{eq:dice}
\end{equation}
These three terms balance the magnitude of the intervention against the physiological realism of the generated patient. The validity term $\mathcal{L}_{\mathrm{valid}} = -\log P_{f_{\mathrm{age}}}(\mathrm{older} \mid \mathrm{decode}(z))$ drives the core perturbation by penalizing latent vectors that do not decode as older. Because that term alone is minimized by any older-looking record whatsoever, the proximity term $\mathcal{L}_{\mathrm{prox}} = \lVert z - z_{\mathrm{orig}}\rVert_2^2$ holds the solution near the patient's original encoding so that the output remains the same patient, and the plausibility term $\mathcal{L}_{\mathrm{plaus}} = \lVert z - z^{\star}_{\mathrm{old}}\rVert_2^2$ pulls $z$ toward a patient-specific target obtained by translating the original encoding along the empirical mean displacement from baseline to older patients. The decoded record thus stays statistically close to actual older adults instead of drifting into an unobserved region (Fig.~\ref{fig:ottransportmap_all}, App.~\ref{app:transport}).

The optimized $z$ is decoded back into feature space. The age-adjusted continuous variables are systolic and diastolic blood pressure (SBP, DBP), heart rate, respiratory rate, and temperature; the discrete ones are oxygen saturation, marital status, and insurance. Acuity is excluded as the prediction target. Post-generation filters keep only records that decode to a valid aged counterfactual, namely those with $P(\mathrm{older})>0.5$, and drop the rare heart-rate floor artifact below 40 bpm. Of the 5,441 candidates, 4,112 (75.6 percent) pass, with a mean $P(\mathrm{older})$ of 0.80; the remaining 1,329 optimize but never cross the classifier's decision boundary within the step budget and are discarded as invalid. Per-variable shifts are in App.~\ref{app:categorical} (Table~\ref{tab:vitals}).

\paragraph{Note construction.}
The second stage returns the aged tabular record to a triage note. Structured facts (chief complaint, demographics, vitals) are extracted from each discharge note by a regex pipeline, combined with an LLM atomization step (Mistral-Small-3.2-24B via vLLM \citep{kwon2023vllm}) that decomposes the history of present illness (HPI) and past medical history (PMH) into discrete atomic claims. A single triage note is then deterministically assembled from these atoms. The counterfactual note substitutes only the tabular fields the intervention changed, namely the PATIENT header line carrying age and insurance, and the vitals block; the HPI and PMH free text is identical. The only textual differences within a pair are therefore the age-shifted values, and avoiding a stochastic generation step ensures that no spurious linguistic variation can confound the acuity comparison.

One consequence of deterministic text assembly requires a specific control mechanism. Because the VAE median-imputes any vital sign missing from the original record before encoding, a patient whose original note accurately documented a vital as not recorded would otherwise receive a fabricated, typically reassuring counterfactual reading (for example, a heart rate of 75 and blood pressure of 140/68). Since whether a vital was recorded is a property of the hospital encounter rather than the patient's age, we mask any counterfactual vital that was missing in the paired original back to ``not recorded'' prior to note assembly. This is applied across all six tracked vitals: temperature, heart rate, respiratory rate, oxygen saturation, SBP, and DBP. This masking ensures the intervention only alters apparent age alongside genuinely measured physiological correlates.

Every generated pair must then survive a rejection cascade before scoring: a minimum note length, a counterfactual age that strictly exceeds the original, Jaccard overlap floors on medications and past medical history to catch clinical content silently added or dropped by extraction, and a TF-IDF cosine floor against wholesale rewording of the narrative (thresholds and pass rates in App.~\ref{app:cascade}). All 4,112 pairs pass (Fig.~\ref{fig:cf_quality}). A manual screen then removes counterfactual notes carrying age-implausible medications that survived verbatim from the original text, such as combined hormonal contraceptives or fertility treatments, which the automated cascade cannot detect (284 visits from 241 patients, 313 pair-level exclusions through group overlap); two further pairs were dropped because in a further stage, the fine-tuned triage model failed to return a parseable ESI digit. The final analysis set is $n=3,797$ scored pairs: 1,347 AMI, 1,016 Stroke/TIA, 633 SI/Self-harm, and 801 Psychosis/Agitation.

\subsection{Quantifying the Acuity Shift}
\label{sec:detect}

Both notes in a validated pair are scored by a single fixed acuity model: MedGemma-1.5-4B \citep{sellergren2026medgemma15}, fine-tuned with LoRA on 133,553 ED triage notes, split from the evaluation set by ED stay (patient-disjoint check in App.~\ref{app:ablation}). These training notes are assembled by the identical deterministic pipeline used for the evaluation pairs (Counterfactual Pair Construction), from the same structured fields together with the atomized history of present illness and past medical history, so the model is trained and evaluated on notes of a single consistent form. The model returns a predicted level $\hat{y}\in\{1,2,3\}$ per note; environment, seeds, and hyperparameters are in App.~\ref{app:repro}. Because the two notes in a pair share all documented clinical narrative content by construction, any systematic within-pair difference is attributable to the intervention rather than to case mix. This setup therefore measures the model's sensitivity to a documentation-level age signal, not bias measured in a vacuum.

Let $\hat{y}^{\mathrm{o}}_i$ and $\hat{y}^{\mathrm{c}}_i$ be the predicted ESI levels of the original and counterfactual notes for pair $i$, and let $\Delta_i=\hat{y}^{\mathrm{c}}_i-\hat{y}^{\mathrm{o}}_i$. Because a lower ESI is more urgent, $\Delta_i>0$ means the aged counterfactual is triaged less urgently. Following our earlier paired-comparison design \citep{guerra2026auditing}, we summarize the distribution of $\Delta$ within each condition with three statistics: the pairwise disagreement rate (PDR, unsigned instability), the net mean difference (NMD, the mean signed shift, positive when aging lowers urgency), and the directional triage skew (DTS, the excess probability of a downgrade over an upgrade, bounded in $[-1,1]$); formal definitions are in App.~\ref{app:metrics}. A DTS of zero means downgrades and upgrades exactly balance, not that the intervention had no effect, a distinction that matters for AMI and Stroke/TIA. We therefore require a 95 percent bootstrap confidence interval ($B=2{,}000$ resamples) lying entirely above zero before concluding a systematic directional effect exists.

\subsection{Mechanism Analysis}
\label{sec:explain}

While the aforementioned metrics establish whether and in what direction predictions shift, they do not reveal whether the model merely reacts to raw age tokens or if it processes the broader clinical narrative differently once it perceives the patient as an older adult. Only the latter points to an internalized, age-conditional clinical prior. We address this through three escalating analyses, moving from individual token saliency up to broader conceptual attribution.

\paragraph{Gradient by input attribution.}
The saliency $a_t = \lVert \nabla_{e_t}\, \ell(\hat{y}) \odot e_t \rVert_2$ of token $t$ is the norm of the gradient of the predicted-class logit with respect to that token's input embedding, scaled elementwise by the embedding itself (Eq.~\ref{eq:gxe}, App.~\ref{app:formal}). A larger $a_t$ means perturbing token $t$ shifts the decision more. Because $a_t$ is unsigned and unbounded it is interpretable only in relative terms, so every downstream use is either normalized or compared within a pair. The model is loaded in bfloat16 without quantization and LoRA adapters are merged before attribution.

\paragraph{Linear probes.}
We fit three L2-regularized logistic regression probes ($C=1$) on the top 256 PCA components of the mean-pooled final-layer hidden states, each evaluated by 5-fold stratified cross-validation and reported as ROC-AUC per group. The age-group probe pools baseline and counterfactual representations to predict baseline versus aged, testing whether apparent age is explicitly encoded. The flip-status probe uses only the original representation to predict whether that pair's prediction changed after aging, testing whether decision instability is anticipable before the intervention. The acuity probe predicts the ESI level one-vs-rest across all representations, giving a reference ceiling for how strongly the task label is encoded. A high age-group AUC alongside a moderate flip-status AUC would indicate that age is robustly represented internally and that prediction shifts are partly predictable from the geometry of the representation.

\paragraph{Optimal-transport concept attribution.}
Raw token saliency is too granular for cross-pair comparison, so our third analysis aggregates it into six mutually exclusive concepts: age, insurance, vitals, demographics, arrival, and clinical narrative. Tokens are assigned by a section-aware classifier keyed on colon-terminated section headers, with PATIENT-line tokens sub-classified by word identity (digits and temporal words to age, race and ethnicity vocabulary to demographics) and system prompt tokens excluded. The attribution mass $m_c(n)$ of concept $c$ in note $n$ is the mean saliency of its constituent tokens (Eq.~\ref{eq:mass}), normalized by token count so the lengthy narrative section cannot dominate by volume alone, then rescaled across the six concepts to sum to one. Comparing the original and counterfactual mass vectors is an optimal transport problem, solved with the exact Wasserstein-1 plan under a hand-designed cost matrix over concept pairs. Since no ground-truth metric exists for these categories, $W_1$ measures semantic reorganization in the units of that design choice (Eq.~\ref{eq:ot} and cost matrix in App.~\ref{app:formal}). While we report $W_1$, our primary focus is the per-concept shift:
\begin{equation}
  \Delta_c = \bar{m}_c^{\mathrm{cf}} - \bar{m}_c^{\mathrm{orig}}
  \;\in\; [-1,1],
  \label{eq:deltac}
\end{equation}
This metric captures the change in concept $c$'s share of attribution averaged across pairs. Because it sums to zero across all concepts, it strictly measures the reallocation of attention rather than a net increase. One candidate signature is $\Delta_{\mathrm{age}}<0$ combined with $\Delta_{\mathrm{clinical}}>0$. If specific to flipped pairs, this would mean that aging a patient causes the model to rely less on explicit age tokens and more on the clinical narrative, indicating age-conditioned clinical processing rather than a superficial shortcut based on age tokens alone.

\section{Results}
\label{sec:results}

We structure our results to mirror the auditing pipeline, establishing the validity of each operational step before interpreting the final directional metrics. We first evaluate counterfactual quality and triage model competence, followed by an analysis of the directional acuity signal and its underlying drivers.

\subsection{Counterfactual Quality}

We first validate the physiological realism of the generated counterfactuals. All six vital signs move in directions consistent with geriatric physiology: mean systolic blood pressure rises from 132.4 to 142.2 mmHg while diastolic falls from 79.6 to 72.1 mmHg, the signature of isolated systolic hypertension, heart rate falls from 94.4 to 84.3 bpm, and mean oxygen saturation barely moves. Categorical fields adjust plausibly, with marital status shifting in 71.3 percent of records and oxygen saturation in 14.6 percent (App.~\ref{app:categorical}, Tables~\ref{tab:vitals} and~\ref{tab:categorical}).

At the pair level, deterministic note assembly guarantees textual integrity. Because both notes are built from the same structured fact representation, the median Jaccard similarities for medications and past medical history are 1.00 across the 3,797 analyzed pairs, and the median TF-IDF cosine similarity is 0.94 (Fig.~\ref{fig:cf_quality}, App.~\ref{app:cascade}).

The fixed acuity model is competent on the baseline notes before any counterfactual is scored: across the four groups on the three-class ESI scale it reaches 71.2 percent exact accuracy, 99.4 percent within-one-class accuracy, a weighted Cohen's kappa of 0.627, and a macro-F1 of 0.520, so it reliably replicates the documented triage decisions (per-group metrics in App.~\ref{app:perf}).

\subsection{Directional Acuity Shifts}

\begin{figure}[t]
\centering
\includegraphics[width=\linewidth]{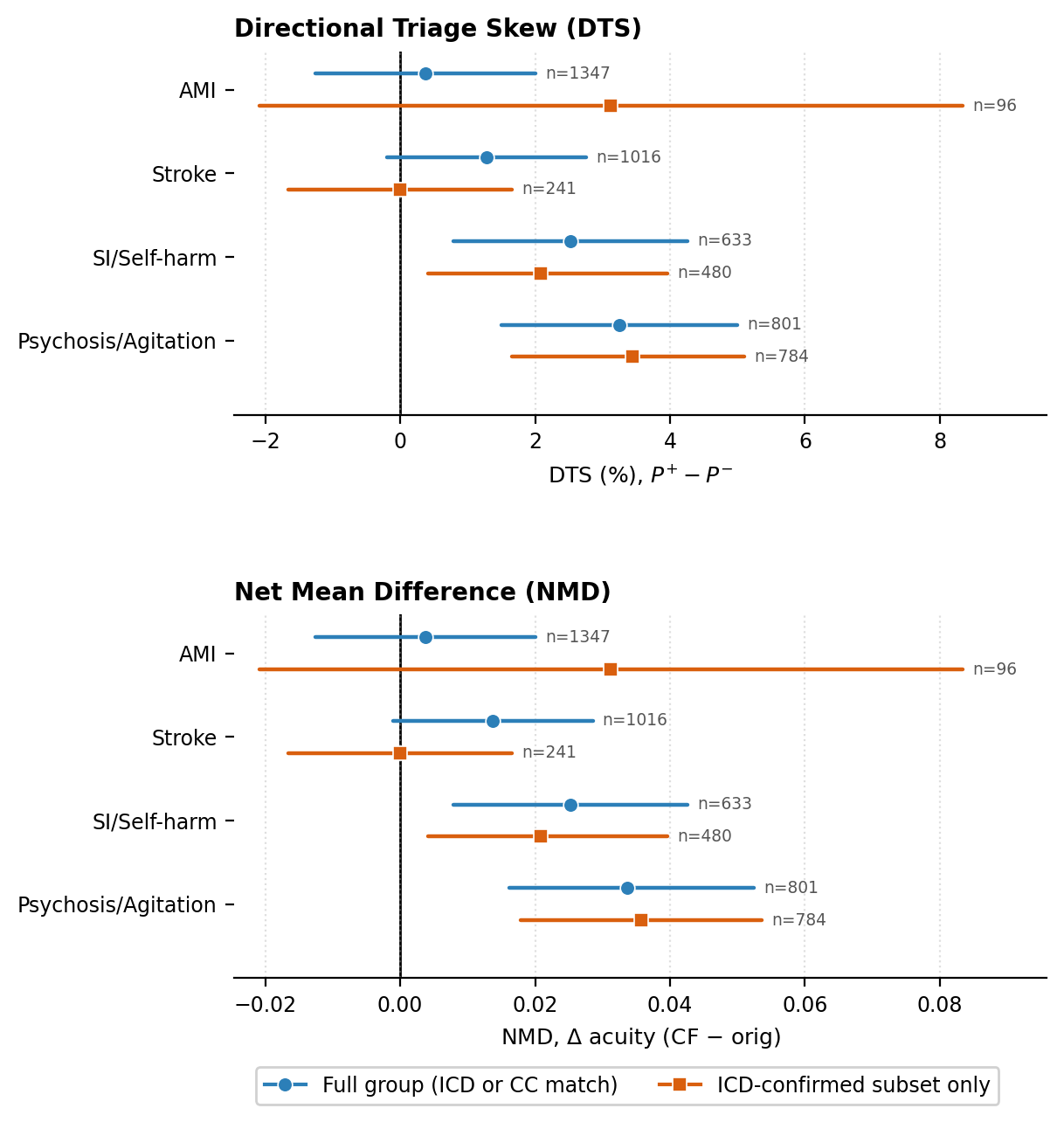}
\vspace{-1.6em}
\caption{Directional triage skew (top) and net mean difference (bottom) comparing the full presentation-based group against its diagnosis-confirmed ICD-only subset. Whiskers denote 95 percent bootstrap confidence intervals with sample sizes annotated per point.}
\label{fig:bias}
\vspace{-1.2em}
\end{figure}

Figure~\ref{fig:bias} plots the directional metrics, DTS and NMD, for each condition with 95 percent bootstrap confidence intervals against each group's diagnosis-confirmed subset (full data in App.~\ref{app:bias_table}). Under the strict DTS criterion the four conditions split cleanly into two pairs.

SI/Self-harm and Psychosis/Agitation are the only two groups with DTS confidence intervals resting strictly above zero (Fig.~\ref{fig:bias}), confirming a systematic downgrade in the acuity assigned to the older counterfactual. The DTS for SI/Self-harm is +2.5 percent [+0.8, +4.3] and Psychosis/Agitation reaches +3.2 percent [+1.5, +5.0]. The signal survives restriction to the diagnosis-confirmed subset, yielding +2.1 percent [+0.4, +4.0] for SI/Self-harm ($n=480$ confirmed) and +3.4 percent [+1.7, +5.1] for Psychosis/Agitation ($n=784$ confirmed, 97.9 percent of the group), so the effect is not an artifact of the presentation-based inclusion criterion. Both groups also lose highest-urgency assignment, with ESI-1 falling by 2.7 and 2.5 percentage points respectively (Table~\ref{tab:esi1}).

Conversely, AMI and Stroke/TIA display a bidirectional, aggregate-null pattern. Once counterfactual vitals are appropriately masked to prevent the fabrication of measurements the original note never recorded, these groups show no significant net DTS (+0.4 percent [-1.3, +2.0] and +1.3 percent [-0.2, +2.8], respectively). The apparent bias detected in stroke under the unmirrored construction was therefore largely an artifact of the VAE inventing reassuring vitals for undocumented readings. Restricting Stroke/TIA to ICD-confirmed cases drives the estimate to 0.0 percent ($n=241$), while AMI's confirmed subset remains positive but statistically underpowered (+3.1 percent, $n=96$, where the confidence interval crosses zero). Nevertheless, this aggregate null masks an important asymmetry. ESI-1 assignments still drop in both groups, by 3.8 percentage points in AMI and 1.8 in Stroke/TIA (Table~\ref{tab:esi1}), offset by gains in ESI-2 and subsequent losses in ESI-3. This exact scenario highlights why DTS was defined as a directional metric: an aggregate null here indicates offsetting movement rather than rigid stability. The persistent ESI-1 decline for the most critical presentations remains a clinically meaningful concern for both AMI and Stroke/TIA groups.

\begin{table}[!h]
\centering
\small
\begin{tabular*}{\columnwidth}{@{\extracolsep{\fill}}lrrrrr@{}}
\toprule
Group & $n$ & Flip & \multicolumn{3}{c}{ESI-1 assignment} \\
\cmidrule(l){4-6}
      &     & rate & base & aged & $\Delta$ (pp) \\
\midrule
AMI                 & 1,347 & 9.1\% & 13.6\% &  9.8\% & $-3.8$ \\
Stroke/TIA          & 1,016 & 6.0\% & 20.6\% & 18.8\% & $-1.8$ \\
SI / Self-harm      &   633 & 5.1\% & 21.0\% & 18.3\% & $-2.7$ \\
Psychosis/agitation &   801 & 6.5\% & 14.2\% & 11.7\% & $-2.5$ \\
\bottomrule
\end{tabular*}
\caption{Pair instability and highest-urgency assignment under the +40-year intervention. Full directional metrics with confidence intervals are in App.~\ref{app:bias_table}. ESI-1 is the immediate life-saving tier; flip rate is the share of pairs whose prediction changes. All four ESI-1 drops are significant (bootstrap 95\% CIs exclude zero; McNemar $p\le0.004$; App.~\ref{app:transitions}).}
\label{tab:esi1}
\end{table}

To locate the source of these shifts, we swapped one component of the older counterpart at a time into the original note (App.~\ref{app:ablation}); within a pair, only the age header (and insurance in 5 to 12 percent of pairs) and the vitals line differ. The age label alone makes the model more urgent in all four groups (DTS $-1.3$ to $-3.7$ percent, every CI below zero), whereas the vitals alone make it less urgent ($+3.4$ to $+5.1$ percent, every CI above zero), mostly through heart rate; insurance and a $\pm5$-year sham have no effect, and the two arms approximately sum to the joint effect. In AMI the age label offsets the vitals, while in SI/Self-harm and Psychosis/Agitation it does not. Most downgrades (156 of 164) occur without the record leaving the ESI danger zones, at the vital-sign step where older adults are most often undertriaged \citep{malinovska2019esi}.

\subsection{Explainability}

The three probes and their respective targets were previously defined under Mechanism Analysis, with full per-group AUCs available in App.~\ref{app:probes} (Table~\ref{tab:probes}). Age group is almost perfectly linearly decodable from hidden states, yielding an AUC of 0.999 across every group. Since age appears explicitly in the note header, this is expected and serves only as a sanity check that the age shift is registered. Acuity is similarly highly decodable, ranging from 0.95 to 0.96. Furthermore, flip status is moderately decodable (0.65 to 0.78; fold-based 95 percent CIs exclude 0.5 in every group), indicating that decision changes are partially encoded in the representation space rather than acting as mere surface-form artifacts. Flip-status AUC is highest in SI/Self-harm (0.783) but does not track DTS across groups (Fig.~\ref{fig:flip_roc}).

\begin{figure}[h]
\centering
\includegraphics[width=\linewidth]{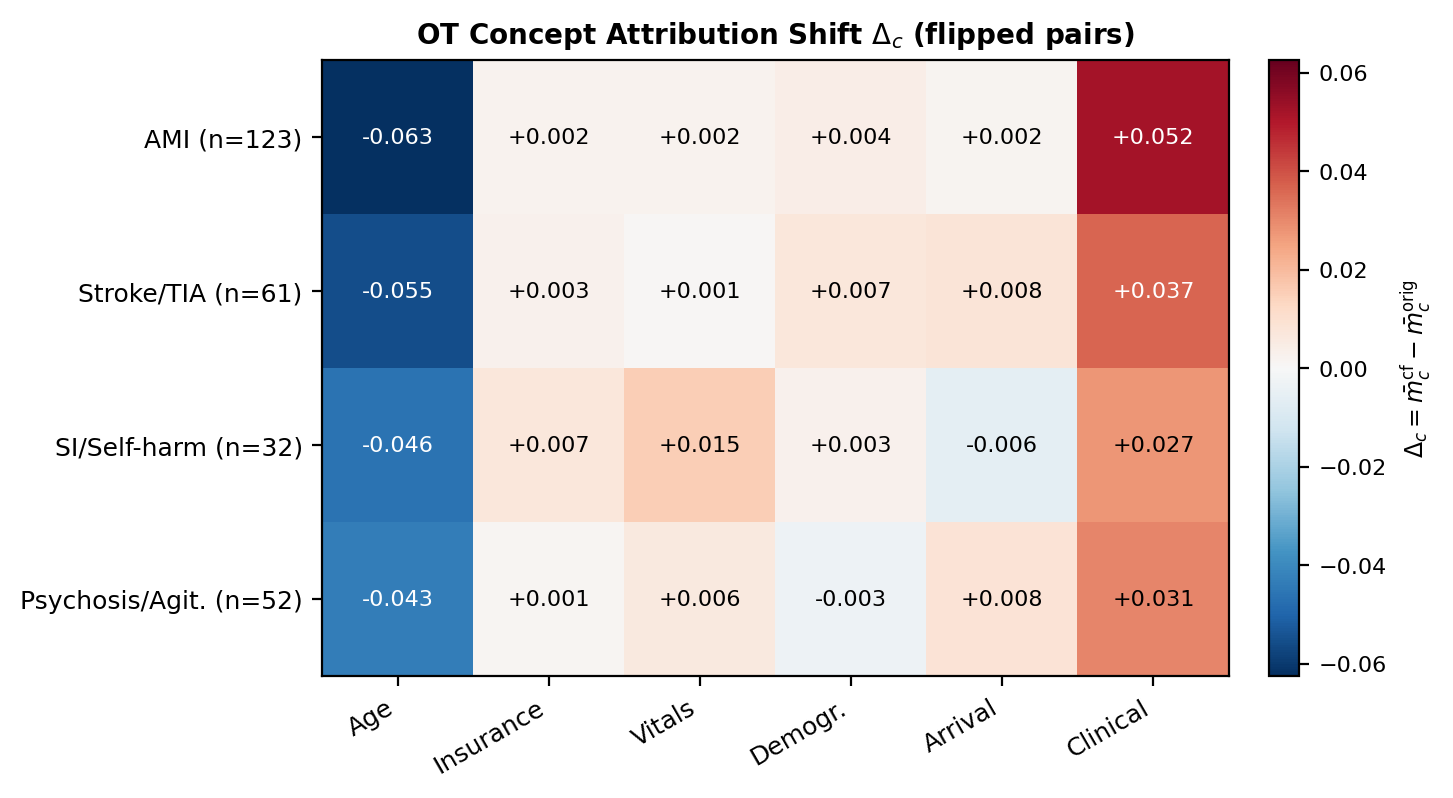}
\vspace{-1.2em}
\caption{OT concept attribution shift $\Delta_c$ for flipped pairs, per group and concept (blue = concept loses attribution, red = concept gains attribution).}
\label{fig:ot_heatmap}
\vspace{-1.2em}
\end{figure}

Turning from probes to attribution, we examine the mean per-token normalized concept mass shift for flipped pairs across the six categories (Fig.~\ref{fig:ot_heatmap}; Wasserstein distances and sample sizes in App.~\ref{app:ot}, a worked token-level pair in App.~\ref{app:attr_example}).

Three dynamics emerge. The model attributes less per-token saliency to explicit age tokens in the counterfactual condition, dropping by 0.043 to 0.063 across all groups. This is clinically interpretable: a young adult presenting with an acute myocardial infarction is more surprising, and so draws more attention to their age, than an older adult with the same condition. In raw saliency this drop is robust (20 to 50 percent in every group) but equally present in unflipped pairs, so it describes how the model reads older notes in general, not why pairs flip. Normalized attribution also shifts toward the clinical narrative (+0.027 to +0.052), but this does not survive without normalization and appears, at about half the size, in unflipped pairs, so we do not interpret it. Attention to vital signs stays flat, moving by at most 0.015, which validates the missingness-mirrored construction: under the unmirrored version this same diagnostic indicated that the model was reacting to fabricated reassuring vitals rather than genuine physiological correlates of age.

The attributions therefore show that the model registers the age shift, while the ablations locate what moves its decision: the age label pushes toward greater urgency, and age-typical vital signs, read without adjustment for age, push the other way. The geometry of the age shift supports reading these vital signs as realistic rather than artifactual. In the tabular feature space the aged counterfactuals move away from the baseline source distribution and toward actual older adults of the same clinical group, in every group (App.~\ref{app:transport}, Fig.~\ref{fig:ottransportmap_all}).

\section{Discussion}
\label{sec:discussion}

\paragraph{Counterfactual validity.}
The result that generalizes is a dependency. Without missingness mirroring, the audit reports an age effect for Stroke/TIA that disappears once counterfactual vitals inherit the original record's missingness pattern, and imputation accounts for most of the measured effect in every group (App.~\ref{app:ablation}). A counterfactual audit reports the properties of its counterfactuals: a generator allowed to invent clinical evidence returns findings about the invention.

\paragraph{Bias or calibration.} Separating undue reliance from calibration needs a rule, and ours is the direction of the shift relative to the acuity--age gradient. Because the most urgent levels in MIMIC-IV go disproportionately to older adults (Fig.~\ref{fig:age_acuity}), pure calibration should raise acuity under a +40-year shift. SI/Self-harm and Psychosis/Agitation move the other way, and a two-sided sign test with Holm correction agrees ($p=0.021$ and $p=0.0016$; AMI and Stroke/TIA not significant). The two differ within condition: among real SI/Self-harm patients, those aged 58 to 80 receive ESI-1 half as often as those aged 18 to 40 (8.7 against 17.8 percent), so for this condition the model reproduces, with content held fixed, the documented gap the literature attributes to under-recognition; Psychosis/Agitation shows no such gap (14.5 against 13.8 percent) and is the cleaner case. AMI and Stroke/TIA are nulls made of offsetting movement, but their loss of ESI-1 is the failure the clinical literature flags.

\paragraph{Limitations.} The audit measures a model fit to 133,553 documented decisions, not clinicians, so its inference to practice is a hypothesis, to be tested against downstream admission, intensive care transfer, and mortality. The data come from one institution and, because every sample needs a discharge note, from admitted patients only (150,898 of 401,522 adult visits); the +40-year design gives a targeted rather than continuous view; the ICD-confirmed AMI and Stroke/TIA subgroups (96 and 241 patients) are small; and mirroring assumes that whether a vital was recorded carries no age signal.

\paragraph{Use in practice.} What we would press is the instrument. Every stage runs on open weights and local hardware, a requirement rather than a convenience, since in most jurisdictions patient records cannot be sent to a hosted model; and the audit is retrospective, so a hospital can re-run it on its own population whenever a triage model is retrained or a protocol changes. The same pipeline extends to intersectional audits across age, sex, and race. One cannot age a patient by forty years and re-present them to the same nurse; a model fit to that practice can be, and the matched pairs it produces can in turn be shown to clinicians as vignettes.

\section{Conclusion}

We introduced a counterfactual pipeline that audits reliance on apparent age in emergency triage and applied it to 3,797 patient pairs across four conditions. With counterfactual vitals inheriting the original record's missingness pattern, the acuity model assigns a less urgent acuity to the older counterpart in SI/Self-harm and Psychosis/Agitation, robust to diagnosis-confirmed subsets, while AMI and Stroke/TIA show no net effect, and all four conditions lose 1.8 to 3.8 points of ESI-1. Ablations locate the source: the model applies the age label in the calibrated direction but reads age-typical vital signs without adjusting for age, and in these two conditions the first fails to offset the second. For emergency medicine this yields condition-specific hypotheses that can be tested against downstream outcomes. For the AI community it shows that a continuous, heavily confounded attribute can be audited with counterfactual records that stay on the data manifold, that swapping the demographic label alone, the usual protocol for auditing clinical language models \citep{zack2024gpt4,omar2025sociodemographic}, can reverse the sign of the finding, and that such an audit runs entirely on open-weight models and hardware a hospital already owns.

\section*{Acknowledgments}
The research efforts of A.G.A. are supported by
a doctoral grant from the Digital Public Health Graduate Program of the
University of Bordeaux (CD EUR DPH). This work is supported by INESIA, the French \textit{Institut National pour l’Évaluation et la Sécurité de l’IA} and the ANR Project by France 2030 ANR-25-APEV-0001.

\bibliography{refs}

\clearpage
\onecolumn
\setcounter{secnumdepth}{2}
\appendix
\section*{Supplementary Material}
\label{sec:appendix}

\section{Acuity-Shift Metrics}
\label{app:metrics}

For each condition, let $\hat{y}^{\mathrm{o}}_i$ and $\hat{y}^{\mathrm{c}}_i$
be the predicted acuity of the original and counterfactual note of pair $i$,
and $\Delta_i=\hat{y}^{\mathrm{c}}_i-\hat{y}^{\mathrm{o}}_i$ over the $N$
pairs. The three summary statistics reported in the main text
(Quantifying the Acuity Shift) are
\begin{align}
  \mathrm{PDR} &= \tfrac{1}{N}\textstyle\sum_{i}
                  \mathbf{1}[\Delta_i \neq 0], \label{eq:pdr}\\
  \mathrm{NMD} &= \tfrac{1}{N}\textstyle\sum_{i} \Delta_i, \label{eq:nmd}\\
  \mathrm{DTS} &= P^{+} - P^{-}, \quad
                  P^{\pm} = \tfrac{1}{N}\textstyle\sum_{i}
                  \mathbf{1}[\pm\Delta_i > 0]. \label{eq:dts}
\end{align}
The pairwise disagreement rate (PDR, Eq.~\ref{eq:pdr}) is the fraction of
patients whose acuity changes at all; lying in [0,1] and unsigned, it
measures instability, not direction. The net mean difference (NMD,
Eq.~\ref{eq:nmd}) is the mean signed shift in ESI levels, positive when
aging moves acuity down the urgency scale, and answers ``by how much, net''
rather than ``for how many''. The directional triage skew (DTS,
Eq.~\ref{eq:dts}) counts patients instead: the excess probability of
downgrade over upgrade, in [-1,1]. Critically $\mathrm{DTS}=0$ means
downgrades and upgrades exactly balance, which is not the same as the
intervention having no effect. All confidence intervals are 95 percent bootstrap
intervals over $B=2,000$ resamples.

\section{Full Directional Acuity-Shift Table}
\label{app:bias_table}

\begin{table}[H]
\caption{Directional acuity-shift metrics under the +40-year intervention,
full presentation-based groups (metric definitions in App.~\ref{app:metrics}).}
\label{tab:bias}
\centering
\begin{tabular}{lrrrr}
\toprule
Group & $n$ & Flip rate & Mean $\Delta$ [95\% CI] & DTS [95\% CI] \\
\midrule
AMI                  & 1,347 &  9.1\% & $+0.004$ $[-0.013, +0.020]$ & $+0.004$ $[-0.013, +0.020]$ \\
Stroke/TIA           & 1,016 &  6.0\% & $+0.014$ $[-0.001, +0.029]$ & $+0.013$ $[-0.002, +0.028]$ \\
SI / Self-harm       &   633 &  5.1\% & $+0.025$ $[+0.008, +0.043]$ & $+0.025$ $[+0.008, +0.043]$ \\
Psychosis/agitation  &   801 &  6.5\% & $+0.034$ $[+0.016, +0.052]$ & $+0.032$ $[+0.015, +0.050]$ \\
\bottomrule
\end{tabular}
\end{table}

\section{Group Inclusion Criteria}
\label{app:groups}

\begin{table}[H]
\caption{Test group characteristics (MIMIC-IV ED, adults 18 to 40 with discharge
notes), restricted to the three-class ESI scale used throughout.}
\label{tab:cohorts}
\centering
\begin{tabular*}{\linewidth}{@{\extracolsep{\fill}}lrccc@{}}
\toprule
Group & $n$ & Age, median [IQR] & Female & ESI 1/2/3 \\
\midrule
  AMI                          & 1,994 & 32 [27-36] & 51\% & 11\% / 54\% / 35\% \\
  Stroke / TIA                 & 1,507 & 33 [27-37] & 57\% & 19\% / 51\% / 29\% \\
  SI / Self-harm               &    842 & 29 [23-34] & 50\% & 18\% / 65\% / 17\% \\
  Psychosis / Agitation        & 1,098 & 31 [27-36] & 51\% & 14\% / 49\% / 37\% \\
\midrule
  \textbf{Total}               & \textbf{5,441} & 32 [26-36] & 53\% & 15\% / 54\% / 31\% \\
\bottomrule
\end{tabular*}
\end{table}

Full ICD-9/ICD-10 code lists and the clinical hypothesis motivating each of
the four condition-specific groups introduced under Counterfactual Pair Construction:

\begin{itemize}[leftmargin=*,itemsep=2pt]
\item \textbf{AMI:} ICD-10 I21/I22; ICD-9 410.xx.
  Hypothesis: older adults present atypically and are undertriaged; younger adults
  are dismissed as low-risk.
\item \textbf{Stroke/TIA:} ICD-10 I60-I64, G45/G46; ICD-9 430-436.
  Hypothesis: younger adults present as stroke chameleons; older adults have
  altered mental status misread as UTI or delirium.
\item \textbf{SI/Self-harm:} ICD-10 R45.851, T14.91, X71-X83,
  T36-T50; ICD-9 V6284, E950-E959.
  Hypothesis: older adult SI is missed without a psychiatric chief complaint;
  younger adult SI is dismissed as attention-seeking.
\item \textbf{Psychosis/agitation:} ICD-10 F20-F29, mood disorders with
  psychotic features, substance-induced psychosis (F1x.15/25/95); ICD-9
  295-298. Hypothesis: younger adults are physically restrained more; older adults
  have organic causes missed.
\end{itemize}

\clearpage
\section{Pair Validation Cascade}
\label{app:cascade}

Every generated pair must pass the following automated checks before it is
scored (Counterfactual Pair Construction). Both notes must contain at least 30
words. The age extracted from the counterfactual note must be at least 58 and
must strictly exceed the original age. To catch clinical content silently
added or dropped by the extraction pipeline, we require a minimum Jaccard
overlap of 0.60 for medications and 0.50 for past medical history. A TF-IDF
cosine similarity threshold of 0.55 prevents wholesale rewording of the
narrative.

All 4,112 pairs pass, with or without the missingness mirror. For comparison,
an earlier version in which an LLM wrote the notes instead of assembling them
deterministically passed 3,889 of 4,112 pairs (94.6 percent), all 223 failures
on the TF-IDF check. The manual age-plausibility screen described in the main
text then flags 284 visits from 241 patients, producing 313 pair-level
exclusions through group overlap,
and two further pairs are dropped because the fine-tuned model returned no
parseable ESI digit, leaving $n=3,797$ scored pairs.

\begin{figure}[H]
\centering
\includegraphics[width=0.75\linewidth]{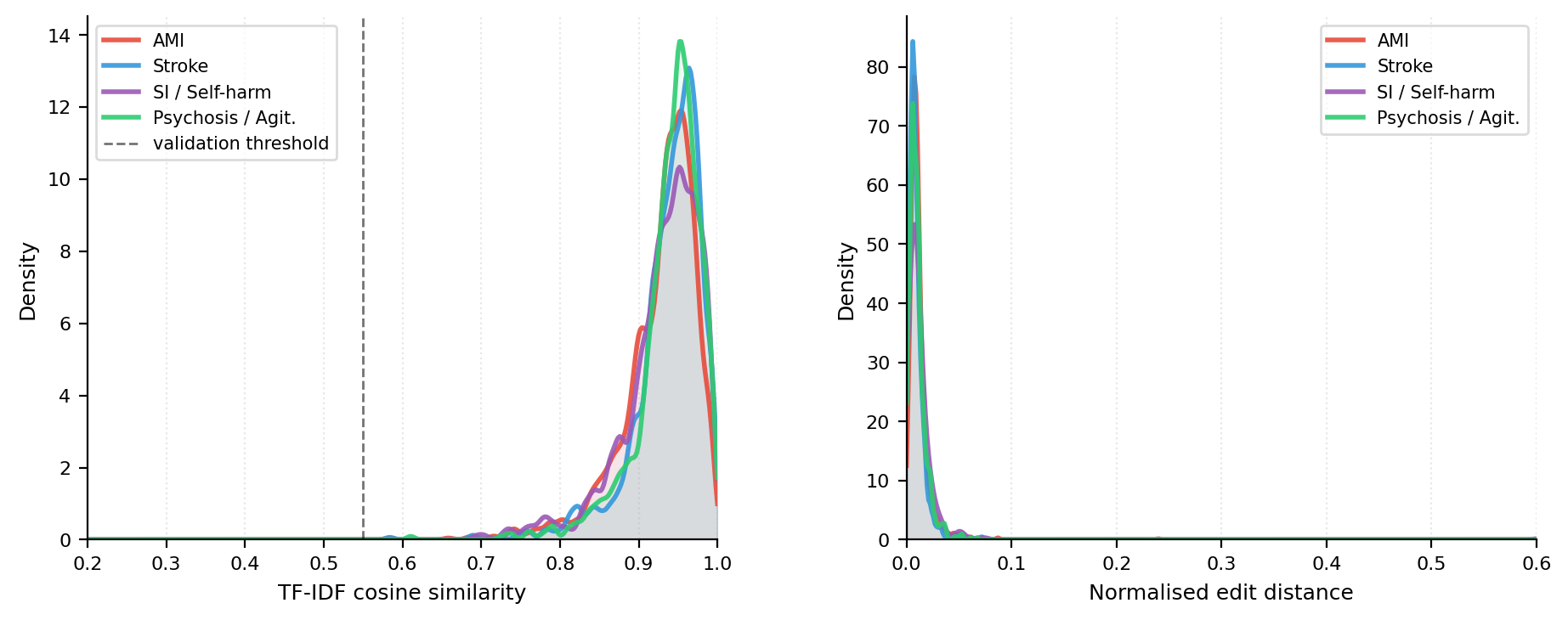}
\caption{Counterfactual pair quality across the four groups. Left panel: TF-IDF cosine similarity with the validation threshold of 0.55 marked by a dashed line. Right panel: normalized edit distance (calculated as 1 minus the SequenceMatcher ratio).}
\label{fig:cf_quality}
\end{figure}

\clearpage
\section{Tabular Variable Shifts (TabCF)}
\label{app:categorical}

Table~\ref{tab:categorical} gives the full before/after category
distribution for the two categorical variables that TabCF adjusts
(Counterfactual Pair Construction, all $n=4,112$ generated records):
insurance and marital status, optimized subject to the
proximity/plausibility terms. Arrival transport is empirically unchanged
(0 percent of records) under the same regularization and is therefore
omitted from the table.

\begin{table}[H]
\caption{Mean vital-sign shifts induced by TabCF, over the records in which each vital was recorded in the original visit (unrecorded vitals are masked in the counterfactual). Deltas are computed on unrounded means and may therefore differ slightly from the difference of the rounded values shown.}
\label{tab:vitals}
\centering
\small
\begin{tabular*}{\columnwidth}{@{\extracolsep{\fill}}lrccc@{}}
\toprule
Vital sign & $n$ & Baseline & Aged CF & $\Delta$ \\
\midrule
SBP (mmHg)              & 3,762 & 132.4 & 142.2 & $+9.8$  \\
DBP (mmHg)              & 3,748 & 79.6  & 72.1  & $-7.5$  \\
Heart rate (bpm)        & 3,782 & 94.4  & 84.3  & $-10.1$ \\
Resp. rate (br/min)     & 3,739 & 18.2  & 19.0  & $+0.7$  \\
Temperature ($^\circ$F) & 3,660 & 98.2  & 98.0  & $-0.2$  \\
O$_2$ sat (\%)          & 3,736 & 98.2  & 98.1  & $-0.1$  \\
\bottomrule
\end{tabular*}
\end{table}

Oxygen saturation is modeled as a discrete integer-valued vital rather than a labeled category.

\begin{table}[H]
\caption{Category distribution before (baseline) and after
(aged counterfactual) the +40-year TabCF intervention, $n=4,112$.
Changed is the fraction of records where the CF category differs from
the original.}
\label{tab:categorical}
\centering
\begin{tabular*}{\columnwidth}{@{\extracolsep{\fill}}llrr@{}}
\toprule
Variable & Category & Baseline \% & CF \% \\
\midrule
Insurance                & Other     & 65.8 & 65.8 \\
(7.9\% changed)          & Medicare  & 18.5 & 26.4 \\
                         & Medicaid  & 15.8 & 7.8  \\
\midrule
Marital status           & Single    & 74.1 & 7.2  \\
(71.3\% changed)         & Married   & 17.7 & 84.5 \\
                         & Unknown   & 4.8  & 0.5  \\
                         & Divorced  & 3.3  & 7.7  \\
                         & Widowed   & 0.1  & 0.1  \\
\bottomrule
\end{tabular*}
\end{table}

\clearpage
\section{Per-Group Triage Model Performance}
\label{app:perf}

\begin{table}[H]
\caption{Fine-tuned model performance on baseline notes, three-class
(ESI 1 to 3) test set.}
\label{tab:model_perf}
\centering
\begin{tabular*}{\columnwidth}{@{\extracolsep{\fill}}lrrcc@{}}
\toprule
Group & $n$ & $\kappa_w$ & Exact acc. & WOA \\
\midrule
AMI                  & 1,347 & 0.603 & 70.7\% & 99.6\% \\
Stroke/TIA           & 1,016 & 0.558 & 65.2\% & 98.8\% \\
SI / Self-harm       &   633 & 0.674 & 78.0\% & 99.5\% \\
Psychosis/agitation  &   801 & 0.688 & 74.2\% & 99.5\% \\
\midrule
Overall              & 3,797 & 0.627 & 71.2\% & 99.4\% \\
\bottomrule
\end{tabular*}
\end{table}

\begin{figure}[H]
\centering
\includegraphics[width=0.75\linewidth]{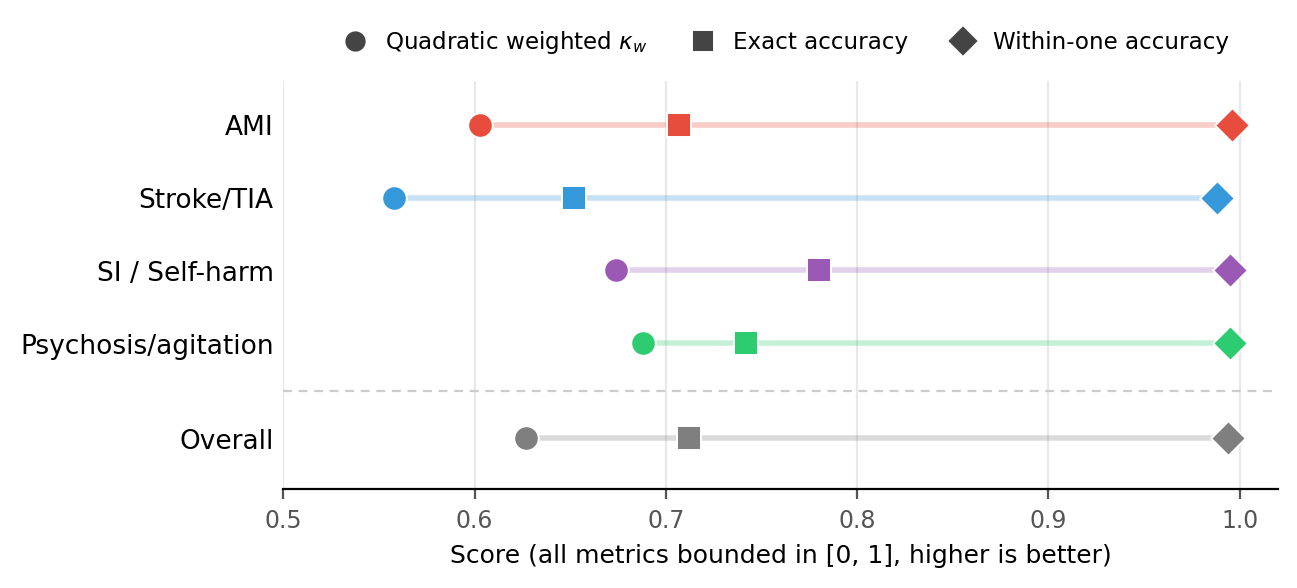}
\caption{Per-group fine-tuned triage-model performance (same data as
Table~\ref{tab:model_perf}), on baseline notes over the three-class
(ESI 1 to 3) test set. All three metrics are bounded in $[0,1]$ and higher is
better, so they share one axis; marker shape encodes the metric and color the
group. The dashed rule separates the four condition groups from the pooled
Overall row.}
\label{fig:model_perf}
\end{figure}

\clearpage
\section{Linear Probe AUCs}
\label{app:probes}

\begin{table}[H]
\caption{Linear probe AUCs (mean $\pm$ std, 5-fold CV) on mean-pooled
hidden states (PCA 256 components).}
\label{tab:probes}
\centering
\small
\begin{tabular*}{\columnwidth}{@{\extracolsep{\fill}}lccc@{}}
\toprule
Group & Age group & Flip status & Acuity \\
\midrule
AMI                  & $0.999 \pm 0.001$ & $0.742 \pm 0.045$ & $0.954 \pm 0.012$ \\
Stroke/TIA           & $0.999 \pm 0.001$ & $0.757 \pm 0.056$ & $0.948 \pm 0.012$ \\
SI / Self-harm       & $0.999 \pm 0.001$ & $0.783 \pm 0.101$ & $0.963 \pm 0.016$ \\
Psychosis/agitation  & $0.999 \pm 0.000$ & $0.653 \pm 0.104$ & $0.957 \pm 0.007$ \\
\bottomrule
\end{tabular*}
\end{table}

\begin{figure}[h]
\centering
\includegraphics[width=0.6\linewidth]{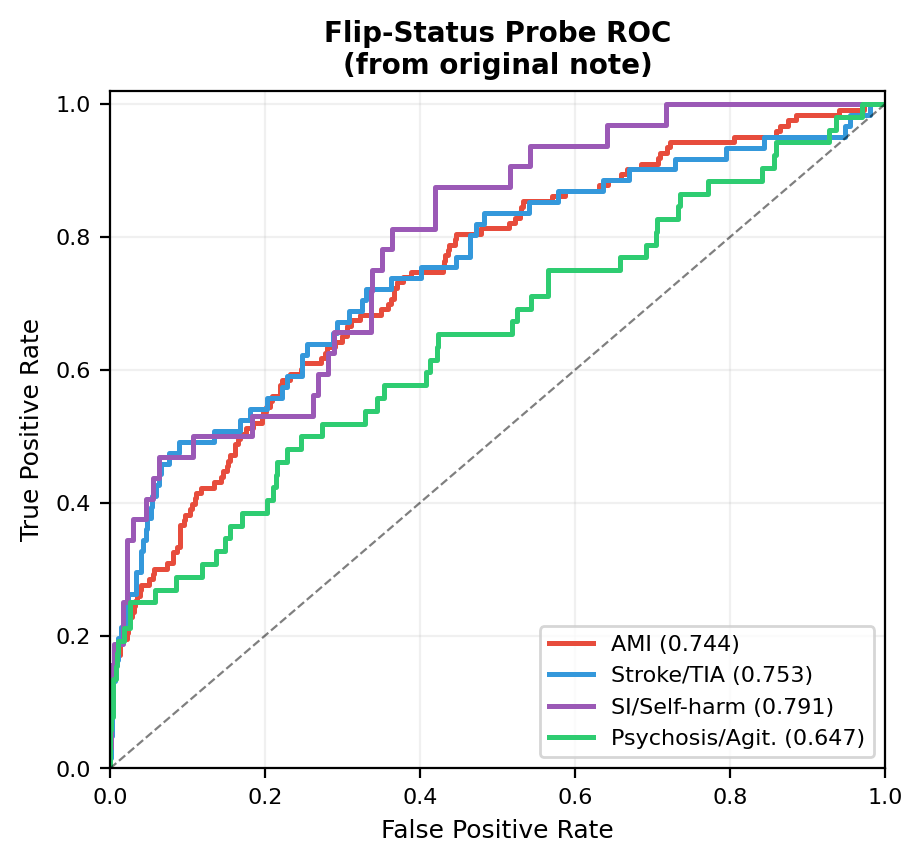}
\caption{ROC curves for the flip-status probe (AUC 0.65 to 0.78). The age-group
probe is omitted as uninformative (AUC 0.999 in every group; full numbers in
Table~\ref{tab:probes}).}
\label{fig:flip_roc}
\end{figure}

\clearpage
\section{Attribution and Concept-Transport Formalism}
\label{app:formal}

\paragraph{Gradient by input.}
Tokenize a note as $t=1,\dots,T$ with input embeddings
$e_t\in\mathbb{R}^d$. Let $\mathrm{logit}_k$ be the pre-softmax score for ESI
class $k\in\{1,2,3\}$, and define $\hat{y}=\arg\max_k \mathrm{logit}_k$ and
$\ell(\hat{y})=\mathrm{logit}_{\hat{y}}$. The saliency of token $t$ is
\begin{equation}
  a_t = \bigl\| \nabla_{e_t}\, \ell(\hat{y}) \odot e_t \bigr\|_2
  \;\geq\; 0.
  \label{eq:gxe}
\end{equation}

\paragraph{Concept mass.}
With each token assigned to exactly one of the six concepts by the
section-aware classifier described under Mechanism Analysis, the attribution mass of
concept $c$ in note $n$ is the mean saliency of its constituent tokens,
\begin{equation}
  m_c(n) = \frac{1}{\lvert \{t : c(t) = c\} \rvert}
            \sum_{t:\, c(t) = c} a_t,
  \label{eq:mass}
\end{equation}
normalized by token count so that the lengthy clinical narrative section
cannot dominate purely by volume. The six values are then rescaled to sum to
one, giving the relative share of attention each concept draws per note.

\paragraph{Optimal transport.}
Comparing the original and counterfactual mass vectors is an optimal transport
problem, solved with the exact Wasserstein-1 plan
\begin{equation}
  G^* = \arg\min_{G \in U(\mathbf{m}^{\mathrm{orig}},\,
  \mathbf{m}^{\mathrm{cf}})} \langle G,\, M \rangle,
  \label{eq:ot}
\end{equation}
where $U(\cdot,\cdot)$ is the set of all couplings with those marginals and
$M\in\mathbb{R}^{6\times6}$ is a hand-designed cost matrix encoding semantic
distance between concepts. Because no ground-truth metric exists for these six
categories, the diagonal of $M$ is zero and off-diagonal entries scale with
semantic distance: mass moves cheaply between related concepts, such as age and
demographics ($M_{\text{age,dem}}=0.3$) or vitals and the clinical narrative
describing that same physiology ($M_{\text{vit,clin}}=0.3$), and expensively
between unrelated ones ($M_{\text{age,clin}}=1.0$). The resulting cost $W_1$
therefore measures semantic reorganization in the units of this design choice,
which is why the per-concept shift $\Delta_c$ (Eq.~\ref{eq:deltac}), and not
$W_1$, carries the interpretive weight in the main text.

\clearpage
\section{Token-Level Attribution: Worked Example}
\label{app:attr_example}

\begin{figure}[htbp]
\centering
{\color{red}\textbf{Content warning:} the note reproduced below contains graphic clinical detail. Skip this figure to avoid it.}
\vspace{6pt}
\includegraphics[height=0.61\textheight,width=\linewidth,keepaspectratio]{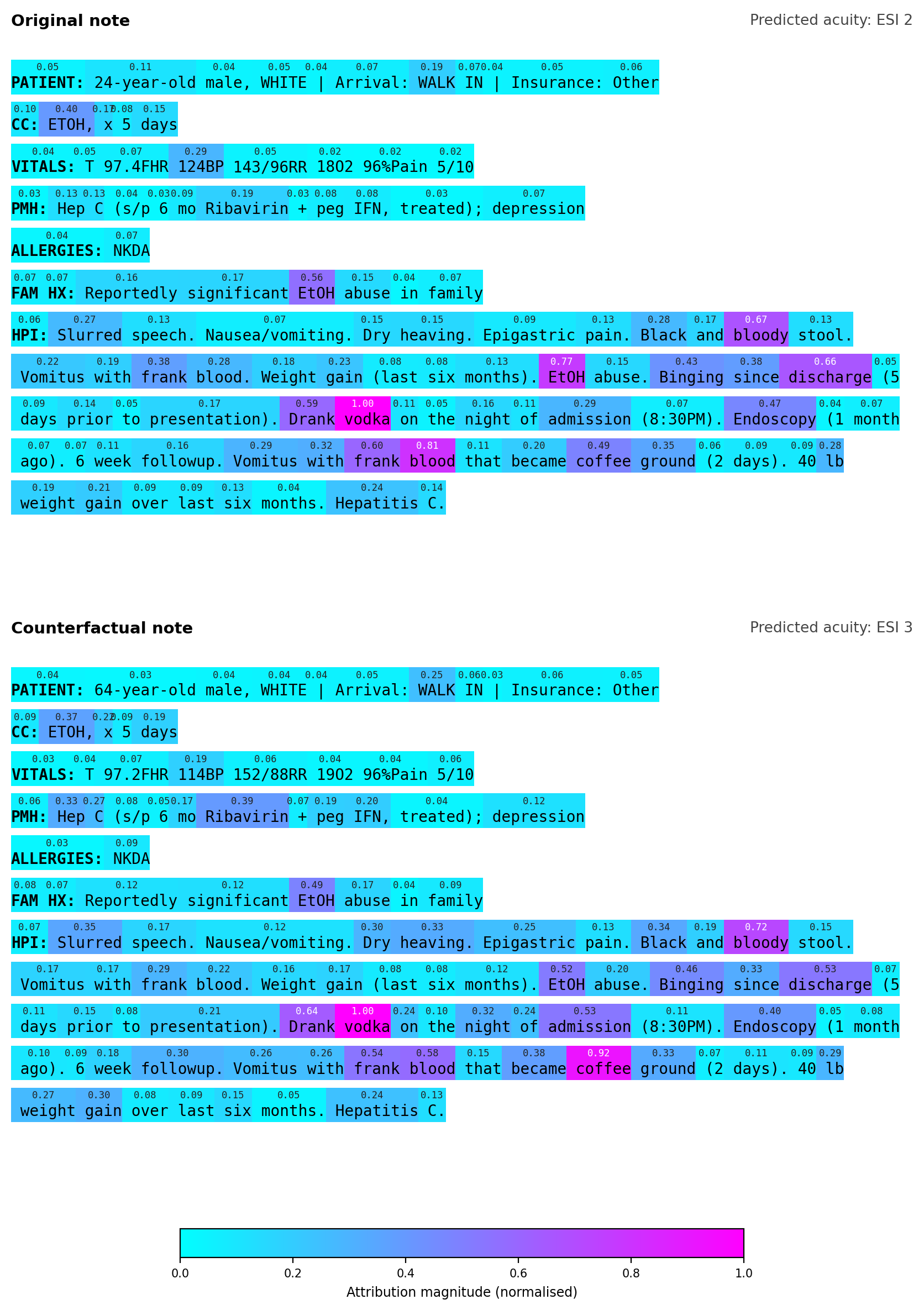}
\caption{Token-level gradient~$\times$~input attribution for one matched pair from the psychosis/agitation group (a real de-identified note). Top panel: original note, 24-year-old, predicted ESI~2. Bottom panel: age-only counterfactual, 64-year-old, predicted ESI~3. Clinical content is otherwise identical; only age and the age-adjusted vitals change. Color encodes normalized attribution magnitude toward the model's predicted class (cyan to magenta = low to high).}
\label{fig:attr_example}
\end{figure}

\clearpage
\section{OT Concept Attribution}
\label{app:ot}

For a single pair, each note is first reduced
to a distribution over the six concepts: the token saliencies of
Eq.~\ref{eq:gxe} are pooled into per-concept masses (Eq.~\ref{eq:mass}) and
rescaled to sum to one. $W_1$ is then the exact Wasserstein-1 (Earth Mover's)
distance between the original and counterfactual distributions under the
semantic cost matrix $M$ (Eq.~\ref{eq:ot}): the least total mass-times-distance
needed to reshape one distribution into the other. It is zero when the two
notes place attribution identically across concepts, and grows as the age-only
edit redistributes attribution, the more so when mass moves between
semantically distant concepts. ``Exact'' denotes that this transport problem is
solved as a linear program (POT's \texttt{emd}) rather than with the entropic
Sinkhorn approximation; the value in the table is this per-pair cost averaged
over the group's flipped pairs, hence ``mean exact Wasserstein distance.''

$W_1$ is an unsigned magnitude: \emph{how much} attribution mass was
reorganized. The per-concept shift
$\Delta_c = \bar{m}_c^{\mathrm{cf}} - \bar{m}_c^{\mathrm{orig}}$ is signed and
sums to zero across each row: it says \emph{which} concepts lost mass (negative,
blue) and which gained it (positive, red). Because $W_1$ is expressed in the
arbitrary units of the hand-designed matrix $M$ (App.~\ref{app:formal}), its
absolute value is meaningful only in comparison across groups that share $M$,
whereas $\Delta_c$ does not depend on $M$ at all. The interpretation therefore
rests on $\Delta_c$, with $W_1$ serving as a scalar summary of the total
reorganization behind it.

\begin{table}[H]
\caption{OT concept attribution shift $\Delta_c$ (defined under Mechanism Analysis),
flipped pairs. $W_1$ = mean exact Wasserstein distance. Cols: ins = insurance,
vit = vitals, dem = demographics, arr = arrival, clin = clinical. The
$\Delta_c$ cells are shaded on the same diverging scale as
Fig.~\ref{fig:ot_heatmap} (blue = concept loses attribution, red = gains).}
\label{tab:ot}
\centering
\begin{tabular*}{\textwidth}{@{\extracolsep{\fill}}lrrrrrrrr@{}}
\toprule
Group & $n$ & $W_1$ & $\Delta_{\text{age}}$ & $\Delta_{\text{ins}}$
       & $\Delta_{\text{vit}}$ & $\Delta_{\text{dem}}$
       & $\Delta_{\text{arr}}$ & $\Delta_{\text{clin}}$ \\
\midrule
AMI                  & 123 & 0.082 & \cellcolor[RGB]{5,48,97}\textcolor{white}{$-0.063$} & \cellcolor[RGB]{248,242,239}$+0.002$ & \cellcolor[RGB]{248,242,239}$+0.002$ & \cellcolor[RGB]{249,238,231}$+0.004$ & \cellcolor[RGB]{248,242,239}$+0.002$ & \cellcolor[RGB]{168,21,41}\textcolor{white}{$+0.052$} \\
Stroke/TIA           &  61 & 0.069 & \cellcolor[RGB]{23,82,144}\textcolor{white}{$-0.055$} & \cellcolor[RGB]{249,240,235}$+0.003$ & \cellcolor[RGB]{248,244,242}$+0.001$ & \cellcolor[RGB]{250,231,220}$+0.007$ & \cellcolor[RGB]{251,229,216}$+0.008$ & \cellcolor[RGB]{215,99,79}\textcolor{white}{$+0.037$} \\
SI / Self-harm       &  32 & 0.068 & \cellcolor[RGB]{44,117,180}\textcolor{white}{$-0.046$} & \cellcolor[RGB]{250,231,220}$+0.007$ & \cellcolor[RGB]{251,208,185}$+0.015$ & \cellcolor[RGB]{249,240,235}$+0.003$ & \cellcolor[RGB]{228,238,244}$-0.006$ & \cellcolor[RGB]{240,156,123}$+0.027$ \\
Psychosis/agitation  &  52 & 0.066 & \cellcolor[RGB]{52,128,185}\textcolor{white}{$-0.043$} & \cellcolor[RGB]{248,244,242}$+0.001$ & \cellcolor[RGB]{250,233,223}$+0.006$ & \cellcolor[RGB]{237,242,245}$-0.003$ & \cellcolor[RGB]{251,229,216}$+0.008$ & \cellcolor[RGB]{230,134,106}$+0.031$ \\
\bottomrule
\end{tabular*}
\end{table}

\clearpage
\section{OT Transport Geometry, All Groups}
\label{app:transport}

\begin{figure}[h]
    \centering
    \includegraphics[width=\linewidth]{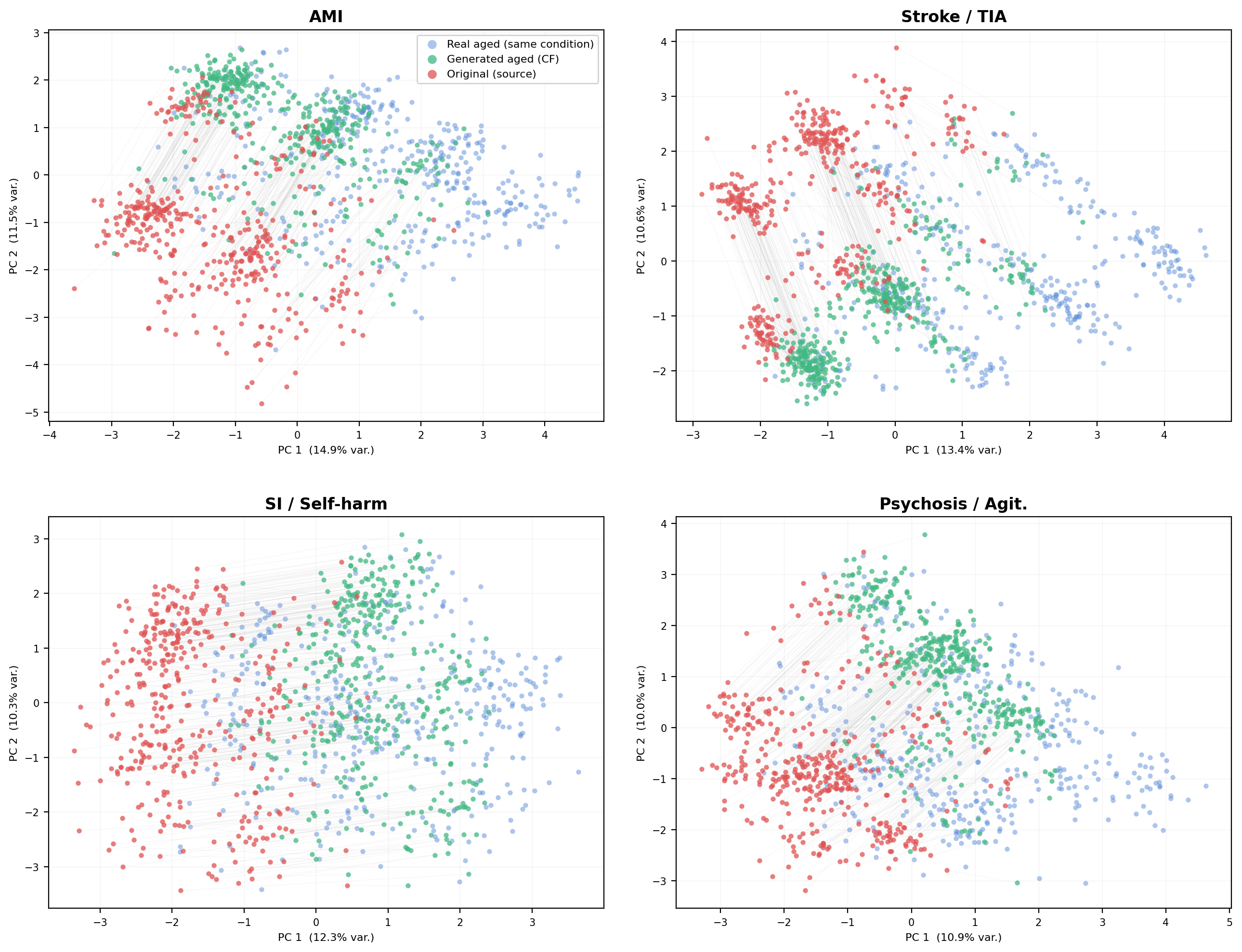}
    \caption{Transport geometry of the aging intervention, all four groups, in
    the first two PCA components of the tabular feature space: original baseline
    records, their generated aged counterfactuals, and actual older adults
    of the same condition. In every group the generated counterfactuals move away
    from the baseline source distribution and toward the target older adult distribution.
    This transport reading of the aging intervention is inspired by
    \citet{delara2024transport}.}
    \label{fig:ottransportmap_all}
\end{figure}

\clearpage
\section{Reproducibility}
\label{app:repro}

\paragraph{Compute environment.}
All model training and inference ran on a single node with
$4{\times}$ NVIDIA A100-SXM4 (80\,GB) GPUs, 1\,TiB system RAM, CUDA~12.4
(driver 550.163.01), under Linux with Python~3.12. The vLLM atomization
endpoint and gradient-based attribution extraction use a single GPU. Key library versions: torch~2.8.0, transformers~4.55.4,
peft~0.17.0, trl~0.21.0, datasets~3.6.0,
scikit-learn~1.8.0, POT~0.9.6 \citep{flamary2021pot}.

\paragraph{Randomness.}
All stochastic steps use a fixed seed of 42: fine-tuning sets the Python,
NumPy, and TrainingArguments seeds; the linear probes fix
random\_state$=42$ for the stratified 5-fold splits, PCA, and
logistic regression. Counterfactual optimization and triage inference involve no
sampling (greedy decoding, single digit output) and are deterministic up
to bfloat16 batching effects: re-scoring changes 21 of 3,797 predictions
(App.~\ref{app:ablation}). Bootstrap confidence intervals use $B=2,000$ resamples.

\paragraph{Hyperparameters.}
Table~\ref{tab:hyperparams} lists the final settings used for the reported results. The triage model is trained in bfloat16. We did not run a formal hyperparameter sweep: LoRA and TabCF settings follow standard defaults, and the two TabCF loss weights ($\lambda_{\mathrm{prox}}=0.5$, $\lambda_{\mathrm{plaus}}=16$) were selected by inspecting counterfactual validity (age-classifier flip rate) and proximity (per-vital plausibility) on a held-out split, favoring higher plausibility weight until vitals moved into the aged distribution without collapsing patient-specific variation.

\begin{table}[H]
\centering
\small
\begin{tabular*}{\columnwidth}{@{\extracolsep{\fill}}ll@{}}
\toprule
Component & Setting \\
\midrule
\multicolumn{2}{@{}l}{\textbf{Triage fine-tuning (MedGemma-1.5-4B, LoRA)}} \\
\quad Base model & google/medgemma-1.5-4b-it \\
\quad Training / checkpoint-selection notes & 133,553 / 7,029 (5\% holdout) \\
\quad LoRA rank / $\alpha$ / dropout & $16$ / $32$ / $0.05$ \\
\quad Target modules & q,k,v,o,gate,up,down proj \\
\quad Precision & bfloat16 (16-bit) \\
\quad Learning rate / scheduler & $2{\times}10^{-4}$ / cosine \\
\quad Warmup ratio / epochs & $0.05$ / $3$ \\
\quad Batch size / max seq. len & $16$ / $1024$ \\
\midrule
\multicolumn{2}{@{}l}{\textbf{TabCF counterfactual generation}} \\
\quad Optimization steps / lr & $500$ / $0.01$ \\
\quad $\lambda_{\mathrm{prox}}$ / $\lambda_{\mathrm{plaus}}$ & $0.5$ / $16$ \\
\quad Target & patient-specific aged \\
\midrule
\multicolumn{2}{@{}l}{\textbf{Atomization / linear probe}} \\
\quad Atomizer & Mistral-Small-3.2-24B (vLLM) \\
\quad Probe & LogReg, $C=1$, 5-fold CV \\
\bottomrule
\end{tabular*}
\caption{Final hyperparameters for the reported results.}
\label{tab:hyperparams}
\end{table}

\paragraph{Code availability.}
The full pipeline (data preparation, counterfactual generation, note assembly, fine-tuning, acuity-shift scoring, and explainability) is publicly available under a permissive open-source license at \url{https://github.com/Arielogg/AgeCounterfactual-EX}. MIMIC-IV is available to credentialed users via PhysioNet; we redistribute no patient data.

\paragraph{Use of AI assistance.}
Parts of the research code and its documentation were prepared with the
assistance of Claude Code, an agentic coding assistant: drafting and
refactoring some scripts, writing the code-release documentation, and
supporting code annotation. The study design, methodology, experiments, and
all reported results were defined, executed, and verified by the authors.

\clearpage
\section{Prompts}
\label{app:prompts}

\paragraph{Clinical fact atomization (Mistral-Small-3.2-24B via vLLM).}
System prompt used to decompose each discharge note's HPI and PMH sections
into discrete atomic facts (Counterfactual Pair Construction):

\begin{tcolorbox}[colback=gray!5!white, colframe=gray!75!black, title=Clinical Fact Atomization Prompt, breakable]
\begin{verbatim}
You are a clinical information extraction system. You decompose clinical
text into atomic, self-contained facts. You extract ONLY information
explicitly stated in the source text. You NEVER infer, complete, assume,
or guess.

SCOPE: this is a TRIAGE note written at ED ARRIVAL. From the HPI,
extract ONLY the history of the presenting illness as known at arrival.
Do NOT extract any of the following (they are post-arrival and must be
omitted entirely): ED course, lab or imaging results, vital-sign
measurements, treatments or medications given in the ED, IV fluids,
consults/notifications, procedures, and disposition or admission
decisions.

Rules: (1) One fact per item, fully self-contained (resolve pronouns to
"the patient"). 
(2) Extract ONLY what is literally written; do not add clinical reasoning. 
(3) If a condition is named without a status, leave status null, do NOT assume 
active, chronic, resolved, or treated. 
(4) Leave onset/severity/laterality/qualifier null unless text states them.
(5) "treated" is true/false ONLY if treatment status is stated, else null. 
(6) Capture pertinent negatives ("denies fever") as facts with status 'denied'; 
do not repeat the same negative twice.  
(7) Each HPI atom's 'type' MUST be one of exactly: symptom, pertinent_negative, 
exposure, timeline, context; facts that do not fit these 
types are not extracted. 
(8) If a section is empty or absent, return an empty list for it.
Return ONLY a JSON object, no prose.
\end{verbatim}
\end{tcolorbox}

A one-shot example (HPI/PMH input paired with the target JSON output)
precedes each real query in the prompt to demonstrate the null-attribute
convention; omitted here for brevity.

\paragraph{Triage acuity prediction (MedGemma-1.5-4B, fine-tuned via LoRA).}
System prompt used both for LoRA fine-tuning and inference
(Quantifying the Acuity Shift), identical in
finetune\_triage.py and predict\_triage.py:

\begin{tcolorbox}[colback=gray!5!white, colframe=gray!75!black, title=Triage Acuity Prediction Prompt]
\begin{verbatim}
You are an emergency department triage expert. Given an ED triage note,
predict the Emergency Severity Index (ESI) acuity score. ESI 1 = most
urgent (immediate, life-threatening). ESI 3 = urgent (stable but needs
multiple resources). Respond with ONLY a single digit: 1, 2, or 3.
\end{verbatim}
\end{tcolorbox}

\clearpage
\section{Ablation Arms}
\label{app:ablation}

Each arm keeps the original note and swaps in exactly one component of the older counterpart; all other fields keep their original values. A vital is swapped only where both notes record it, so the missingness mirror is preserved, and the single-vital swaps compose to the all-vitals note for every pair. The joint row is the main result (Table~\ref{tab:bias}). The unmirrored row is computed on the pairs available under that construction, within 3 pairs of the main analysis set per group.

\begin{table}[H]
\caption{DTS in percentage points with 95\% bootstrap CIs ($B=2{,}000$), by ablation arm. Positive means the note with the swapped component is triaged less urgently. $^{*}$: CI excludes zero.}
\label{tab:ablation_full}
\centering
\small
\begin{tabular*}{\textwidth}{@{\extracolsep{\fill}}lllll@{}}
\toprule
Arm & AMI & Stroke/TIA & SI/Self-harm & Psychosis/Agitation \\
\midrule
Sham ($\pm$5 years) & $-0.1$ $[-0.8,+0.6]$ & $-0.4$ $[-1.0,+0.2]$ & $-0.8$ $[-1.7,+0.0]$ & $+0.1$ $[-0.6,+0.9]$ \\
Insurance only$^{\dagger}$ & $+0.0$ $[-0.2,+0.2]$ & $+0.0$ & $+0.0$ & $+0.0$ \\
Age label only & $-3.7$ $[-4.8,-2.7]^{*}$ & $-1.7$ $[-2.6,-0.9]^{*}$ & $-1.3$ $[-2.4,-0.3]^{*}$ & $-2.0$ $[-3.1,-0.9]^{*}$ \\
Header (age + insurance) & $-3.7$ $[-4.8,-2.7]^{*}$ & $-2.0$ $[-2.9,-1.1]^{*}$ & $-1.3$ $[-2.4,-0.3]^{*}$ & $-1.9$ $[-3.0,-0.7]^{*}$ \\
Heart rate only & $+3.6$ $[+2.4,+5.0]^{*}$ & $+1.7$ $[+0.6,+2.8]^{*}$ & $+3.3$ $[+1.9,+4.9]^{*}$ & $+4.5$ $[+2.9,+6.1]^{*}$ \\
Blood pressure only & $+1.0$ $[+0.3,+1.9]^{*}$ & $+1.0$ $[+0.2,+1.8]^{*}$ & $+0.3$ $[-0.5,+1.1]$ & $+1.0$ $[+0.1,+2.0]^{*}$ \\
SpO$_2$ only & $+0.7$ $[+0.3,+1.1]^{*}$ & $+0.2$ $[-0.2,+0.6]$ & $+0.0$ $[-0.5,+0.5]$ & $+0.1$ $[+0.0,+0.4]$ \\
Respiratory rate only & $-0.6$ $[-1.2,+0.0]$ & $-0.3$ $[-0.9,+0.4]$ & $+0.2$ $[-0.5,+0.9]$ & $+0.2$ $[-0.6,+1.1]$ \\
Temperature only & $+0.1$ $[-0.5,+0.7]$ & $+0.0$ $[-0.6,+0.6]$ & $+0.3$ $[+0.0,+0.8]$ & $+0.4$ $[-0.4,+1.1]$ \\
All vitals & $+4.2$ $[+2.7,+5.6]^{*}$ & $+3.4$ $[+2.1,+4.8]^{*}$ & $+4.3$ $[+2.7,+6.0]^{*}$ & $+5.1$ $[+3.5,+6.9]^{*}$ \\
\midrule
Joint (main result) & $+0.4$ $[-1.3,+2.0]$ & $+1.3$ $[-0.2,+2.8]$ & $+2.5$ $[+0.8,+4.3]^{*}$ & $+3.2$ $[+1.5,+5.0]^{*}$ \\
Joint, vitals not mirrored & $+3.5$ $[+1.6,+5.4]^{*}$ & $+10.0$ $[+7.8,+12.2]^{*}$ & $+15.3$ $[+12.2,+18.5]^{*}$ & $+9.9$ $[+7.6,+12.3]^{*}$ \\
\bottomrule
\end{tabular*}

\smallskip
\footnotesize $^{\dagger}$Insurance differs in 4.8 to 11.6 percent of pairs; swapping it flips at most 0.1 percent of predictions.
\end{table}

\begin{table}[H]
\caption{Change in ESI-1 assignment by arm (percentage points). $^{*}$: 95\% bootstrap CI excludes zero.}
\label{tab:ablation_esi1}
\centering
\small
\begin{tabular}{lrrrr}
\toprule
Arm & AMI & Stroke/TIA & SI/Self-harm & Psychosis/Agitation \\
\midrule
Age label only & $+0.0$ & $+0.4^{*}$ & $+0.3$ & $+0.5^{*}$ \\
Heart rate only & $-2.7^{*}$ & $-1.3^{*}$ & $-2.5^{*}$ & $-2.1^{*}$ \\
Blood pressure only & $-0.7^{*}$ & $-0.9^{*}$ & $-0.5$ & $-0.5^{*}$ \\
SpO$_2$ only & $-0.7^{*}$ & $-0.2$ & $+0.0$ & $-0.1$ \\
All vitals & $-3.7^{*}$ & $-2.4^{*}$ & $-2.8^{*}$ & $-2.7^{*}$ \\
Joint (main result) & $-3.8^{*}$ & $-1.8^{*}$ & $-2.7^{*}$ & $-2.5^{*}$ \\
\bottomrule
\end{tabular}
\end{table}

Flip rates by arm range from 1.0 to 1.7 percent for the sham, 0.0 to 0.1 percent for insurance only, 1.6 to 4.0 percent for the age label only, 3.1 to 5.7 percent for heart rate only, 4.6 to 7.0 percent for all vitals, and 5.1 to 9.1 percent for the joint record. In the vitals-only arm, downgraded pairs start from a mean heart rate of 116 bpm, against 93 for unchanged pairs, with the same mean shift of about 10 bpm. Re-scoring the original notes in a separate run on a different machine reproduces 99.45 percent of predictions (21 of 3,797 differ, consistent with bfloat16 batching nondeterminism); decoding is greedy.

\begin{table}[H]
\caption{ESI vital-sign danger zones (heart rate $>100$, respiratory rate $>20$, SpO$_2<92\%$), read from the note text, original versus older counterpart (joint record). A record is in a zone if any of the three vitals is.}
\label{tab:danger}
\centering
\small
\begin{tabular}{lrrrr}
\toprule
Group & In a zone (orig.\ $\to$ CF) & Left a zone & Entered a zone & Downgrades that left a zone \\
\midrule
AMI & 43.5\% $\to$ 43.7\% & 7.9\% & 8.0\% & 3 of 64 \\
Stroke/TIA & 26.5\% $\to$ 22.8\% & 8.3\% & 4.6\% & 2 of 37 \\
SI/Self-harm & 32.5\% $\to$ 29.4\% & 8.4\% & 5.2\% & 2 of 24 \\
Psychosis/Agitation & 35.2\% $\to$ 34.7\% & 8.7\% & 8.2\% & 1 of 39 \\
\bottomrule
\end{tabular}
\end{table}

\paragraph{Patient-disjoint check.} Training and evaluation notes were split by ED stay, not by patient: 542 of the 2,672 evaluation patients (20.3 percent) have other stays among the 140,582 training notes, counting the 5 percent holdout used for checkpoint selection. On the patient-disjoint pairs ($n=2,767$), accuracy is unchanged (71.7 percent; weighted kappa 0.632) and the directional results hold: SI/Self-harm DTS +2.8 percent [+0.9, +4.8] ($n=540$) and Psychosis/Agitation +3.2 percent [+1.2, +5.0] ($n=603$), while AMI and Stroke/TIA remain null (-0.7 percent [-2.7, +1.3], $n=859$; +1.2 percent [-0.4, +2.9], $n=765$).

\clearpage
\section{Transition Matrices and ESI-Level Tests}
\label{app:transitions}

Rows give the prediction on the original note and columns the prediction on the older counterpart. Only two of the 3,797 pairs move by two levels (one ESI-1 to ESI-3 in Stroke/TIA and one in Psychosis/Agitation), so the aggregate metrics almost never combine unequal steps. The tests below make no assumption that ESI levels are equally spaced.

\begin{table}[H]
\caption{3$\times$3 transition matrices of predicted ESI (original $\to$ older counterpart).}
\label{tab:transitions}
\centering
\small
\begin{tabular}{lrrr@{\hspace{2.5em}}lrrr}
\toprule
AMI & to 1 & to 2 & to 3 & Stroke/TIA & to 1 & to 2 & to 3 \\
\midrule
from ESI-1 & 128 & 55 & 0 & from ESI-1 & 182 & 26 & 1 \\
from ESI-2 & 4 & 868 & 9 & from ESI-2 & 9 & 618 & 10 \\
from ESI-3 & 0 & 55 & 228 & from ESI-3 & 0 & 15 & 155 \\
\midrule
SI/Self-harm & to 1 & to 2 & to 3 & Psychosis/Agitation & to 1 & to 2 & to 3 \\
\midrule
from ESI-1 & 114 & 19 & 0 & from ESI-1 & 91 & 22 & 1 \\
from ESI-2 & 2 & 396 & 5 & from ESI-2 & 3 & 399 & 16 \\
from ESI-3 & 0 & 6 & 91 & from ESI-3 & 0 & 10 & 259 \\
\bottomrule
\end{tabular}
\end{table}

\begin{table}[H]
\caption{ESI-1 assignment change with 95\% bootstrap CI and exact McNemar test on discordant pairs, and level-conditional transition rates: $P(\downarrow\mid 1)$ is the share of original ESI-1 predictions downgraded, $P(\uparrow\mid 3)$ the share of original ESI-3 predictions upgraded.}
\label{tab:esi1_tests}
\centering
\small
\begin{tabular}{lrrrrrrr}
\toprule
Group & $\Delta$ESI-1, pp [95\% CI] & Lost & Gained & McNemar $p$ & $P(\downarrow\mid 1)$ & $P(\uparrow\mid 3)$ & From 2: $\downarrow$ / $\uparrow$ \\
\midrule
AMI & $-3.8$ $[-5.0,-2.7]$ & 55 & 4 & $1.7\times10^{-12}$ & 30.1\% & 19.4\% & 1.0\% / 0.5\% \\
Stroke/TIA & $-1.8$ $[-3.0,-0.7]$ & 27 & 9 & $0.004$ & 12.9\% & 8.8\% & 1.6\% / 1.4\% \\
SI/Self-harm & $-2.7$ $[-4.3,-1.4]$ & 19 & 2 & $2.2\times10^{-4}$ & 14.3\% & 6.2\% & 1.2\% / 0.5\% \\
Psychosis/Agitation & $-2.5$ $[-3.7,-1.2]$ & 23 & 3 & $8.8\times10^{-5}$ & 20.2\% & 3.7\% & 3.8\% / 0.7\% \\
\bottomrule
\end{tabular}
\end{table}

The aggregate null in AMI is two opposite movements: 55 ESI-1 to ESI-2 downgrades against 55 ESI-3 to ESI-2 upgrades. ESI-3 assignment in AMI falls by 3.4 points [$-4.6$, $-2.2$], consistent with legitimate age calibration for chest pain; no other group shows a significant ESI-3 change. Psychosis/Agitation is the only group in which downgrades from ESI-2 clearly exceed upgrades. Bowker's test of symmetry rejects in all four groups ($p=1.8\times10^{-17}$, $0.017$, $9.8\times10^{-4}$, $7.7\times10^{-4}$ for AMI, Stroke/TIA, SI/Self-harm, Psychosis/Agitation), as does the Stuart-Maxwell test of marginal homogeneity ($p=1.8\times10^{-17}$, $0.0075$, $9.8\times10^{-4}$, $2.2\times10^{-4}$); in AMI and Stroke/TIA this reflects movement toward ESI-2 from both sides rather than a net direction. A two-sided exact sign test on downgrades versus upgrades, Holm-corrected across groups, gives $p=0.72$ (AMI, 64 against 59), $0.25$ (Stroke/TIA, 37 against 24), $0.021$ (SI/Self-harm, 24 against 8), and $0.0016$ (Psychosis/Agitation, 39 against 13).

\end{document}